\documentclass{article}

\usepackage{microtype}
\usepackage{graphicx}
\usepackage{subcaption}
\usepackage{booktabs} 

\usepackage{hyperref}

 \usepackage[preprint]{style/icml2027}

\usepackage{amsmath}
\usepackage{amssymb}
\usepackage{mathtools}
\usepackage{amsthm}
\usepackage{multirow}
\usepackage{makecell}

\usepackage[capitalize,noabbrev]{cleveref}

\theoremstyle{plain}
\newtheorem{theorem}{Theorem}[section]
\newtheorem{proposition}[theorem]{Proposition}

\theoremstyle{definition}

\theoremstyle{remark}

\usepackage[textsize=tiny]{todonotes}

\icmltitlerunning{MaGA: Manifold Geometry Averaging}

\begin{document}
\twocolumn[

\icmltitle{Manifold Geometry Averaging for Robust $\mathcal{SO}(3)$ Rotation Estimation}



  \icmlsetsymbol{equal}{*}

  \begin{icmlauthorlist}
    \icmlauthor{Huayi Zhou}{szu}
    \icmlauthor{Yiyang Han}{icl}
    \icmlauthor{Wei Gao}{dexforce}
    \icmlauthor{Hui Huang}{szu}
  \end{icmlauthorlist}

  \icmlaffiliation{szu}{Guangdong Provincial Key Laboratory of Visual Media and Multidimensional Intelligence, College of Computer Science and Software Engineering, Shenzhen University, China}
  \icmlaffiliation{icl}{Imperial College London, U.K.}
  \icmlaffiliation{dexforce}{DexFroce, Shenzhen}

 \icmlcorrespondingauthor{Hui Huang}{huihuang@szu.edu.cn}

  \icmlkeywords{SO(3) Rotation Estimation, Manifold Geometry Averaging, Equivariant Representation Learning, Geometric Deep Learning}


  \vskip 0.3in
]



\printAffiliationsAndNotice{}  

\begin{abstract}
While specialized manifold models for 3D rotation estimation often suffer from theoretical complexity and poor scalability, simpler continuous parameterizations remain vulnerable to input perturbations that amplify into high-variance tangent noise on $\mathcal{SO}(3)$. Existing augmentation and aggregation remedies fail to resolve this cleanly, as naive Euclidean averaging violates orthogonality whereas iterative intrinsic means or test-time ensembles incur prohibitive overhead. To bridge this gap, we propose \textbf{MaGA} (\textbf{Ma}nifold \textbf{G}eometry \textbf{A}veraging), a training framework on 6D representations unifying closed-form chordal $L_2$ SVD averaging, consistency contraction toward the manifold barycenter, and $\mathbb{Z}_2$-mirror equivariant constraints. By distilling multi-branch geometric consensus into a single forward pass, MaGA achieves uncontroversial state-of-the-art accuracy across three human head pose estimation and one object rotation regression benchmarks with zero inference overhead, offering a general, plug-and-play paradigm for robust $\mathcal{SO}(3)$ regression.
\end{abstract}
\section{Introduction}

Estimating 3D rotations on the special orthogonal group $\mathcal{SO}(3)$ is a core geometric primitive underlying 3D head pose estimation  \cite{hsu2018quatnet, hempel20226d, zhou2025semi}, 6-DoF object pose estimation \cite{xiang2018posecnn, wen2024foundationpose, ousalah2026cov2pose}, and visuomotor robotic manipulation \cite{yang2024equibot, zhu2025se3, zhu2026equact}. Despite its ubiquity, training deep neural networks to regress rotations reliably remains challenging due to the non-Euclidean curvature of $\mathcal{SO}(3)$. Existing research broadly splits into two tracks. One line of work constructs specialized manifold formulations—such as Matrix Fisher \cite{mohlin2020probabilistic}, rotation Laplace distributions \cite{yin2023a}, or spherical harmonic equivariant networks \cite{klee2023image, scarvelis2025symmetry}. While expressive, these designs often entail complex partition functions, heavy compute, or tight coupling to specific input modalities. Conversely, simpler continuous parameterizations \cite{zhou2019continuity} offer clean architectural modularity, yet a vanilla single-branch regressor remains vulnerable to nuisance appearance variations (\textit{e.g.}, occlusion, illumination, and cropping \cite{devries2017improved}), which nonlinear network layers readily amplify into high-variance prediction noise in the tangent space of $\mathcal{SO}(3)$.

Aggregating predictions across perturbed views offers a direct route to suppressing estimation variance, as revealed by consistency regularization in semi-supervised visual recognition \cite{sohn2020fixmatch} and rotation estimation \cite{yin2022fishermatch}. In parallel, geometric averaging on $\mathcal{SO}(3)$ has been extensively studied from Riemannian foundations \cite{moakher2002means, hartley2013rotation} to multiple rotation averaging (MRA) \cite{lee2022hara} and group-equivariant frame averaging \cite{puny2022frame, dym2024equivariant}. However, existing averaging paradigms do not directly resolve single-image supervised regression: MRA optimizes relative rotations across multi-camera graphs rather than single-view appearance perturbations, whereas frame averaging evaluates group orbits at test time, multiplying inference latency. Moreover, adapting multi-augmentation averaging to $\mathcal{SO}(3)$ training requires care: arithmetic averaging in Euclidean space breaks orthogonality, Gram-Schmidt orthogonalization \cite{zhou2019continuity} introduces an asymmetric bias toward the leading basis vector, and iterative geodesic Fréchet means \cite{lou2020differentiating} inflate backpropagation cost.

\begin{figure*}[t]
	\centering
	\includegraphics[width=0.925\textwidth]{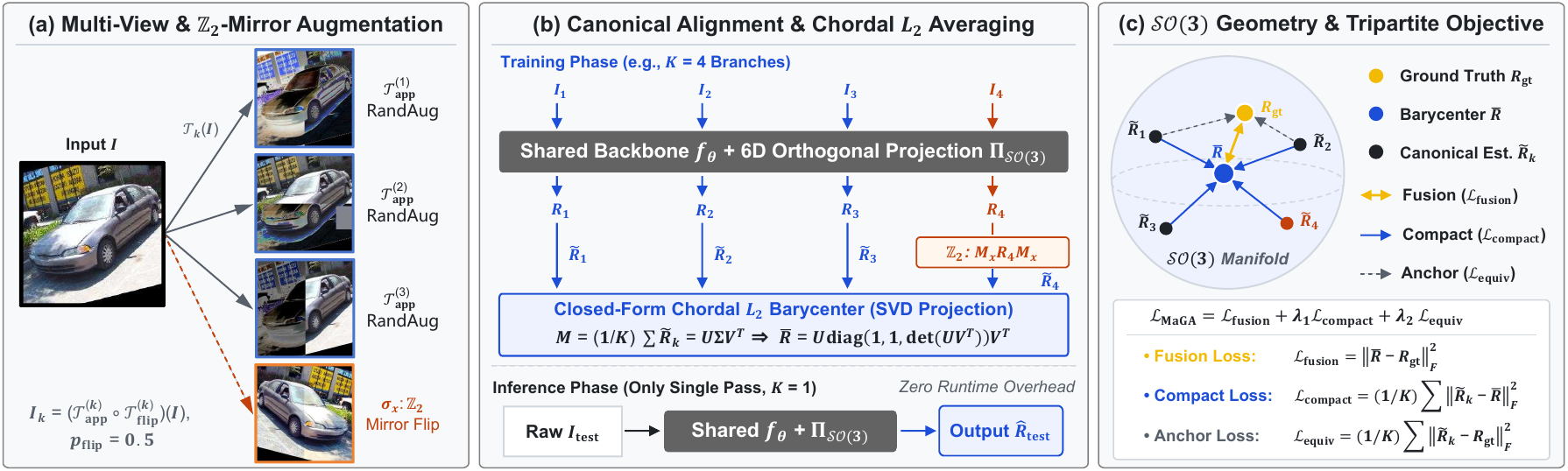}
	\vspace{-5pt}
	\caption{\textbf{Overview of the proposed MaGA framework.} \textbf{(a)}~Training images undergo $K$ appearance perturbations and horizontal mirror ($\mathbb{Z}_2$) reflections. \textbf{(b)}~A shared backbone predicts 6D rotations that are canonically aligned and aggregated via closed-form chordal $L_2$ SVD projection, whereas inference uses a single unaugmented pass ($K=1$) with zero runtime overhead. \textbf{(c)}~On $\mathcal{SO}(3)$, a tripartite objective supervises the fused barycenter, contracts branch variance, and enforces equivariance.}
	\label{fig:framework}
	\vspace{-10pt}
\end{figure*}

To bridge this gap, we here introduce \textbf{MaGA} (\textbf{Ma}nifold \textbf{G}eometry \textbf{A}veraging), a plug-and-play training framework operating on standard 6D representations. As illustrated in Figure~\ref{fig:framework}, MaGA generates $K$ augmented views per training sample—spanning photometric perturbations and horizontal reflections—and jointly optimizes three geometric objectives: \textbf{(i)} a fusion loss that projects the multi-branch matrix mean onto $\mathcal{SO}(3)$ via Singular Value Decomposition (SVD) \cite{levinson2020analysis}, yielding the closed-form chordal $L_2$ barycenter; \textbf{(ii)} a compactness loss \cite{wen2016discriminative, berthelot2019mixmatch} that pulls individual branch predictions toward this barycenter to curb tangent-space dispersion; and \textbf{(iii)} an equivariant constraint enforcing perturbation invariance alongside exact $\mathbb{Z}_2$-mirror reflection equivariance \cite{cohen2016group, puny2022frame} via matrix conjugation. Although a standard single-branch 6D regressor may trail intricate manifold architectures on its own, MaGA unlocks effortless \textbf{training-time scalability}: on complex, noisy datasets, simply increasing $K$ smoothly elevates accuracy past specialized SOTA models. Because the compactness objective distills multi-branch geometric consensus into the shared backbone, inference requires only a single pass with zero runtime overhead.

We validate both the empirical efficacy and underlying optimization mechanics of MaGA across four benchmarks: constrained and unconstrained 3D head pose estimation on BIWI \cite{fanelli2013random}, 300W-LP\&AFLW2000 \cite{zhu2016face}, and DAD-3DHeads \cite{martyniuk2022dad}, alongside full-range 3D object rotation estimation on Pascal3D+ \cite{xiang2014beyond}. Without task-specific architectural changes, MaGA achieves state-of-the-art accuracy across all datasets. Furthermore, compute-matched controls ($K\times$ epochs or batch sizes) confirm that these gains arise from geometric variance reduction rather than extra data exposure, while theoretical and ablation analyses establish why isotropic SVD chordal projection outperforms Gram-Schmidt and why uniform weighting avoids the branch collapse induced by learnable attention.

In summary, our main contributions are threefold: \textbf{(1) Scalable Training-Time Manifold Aggregation:} We propose MaGA, which unifies closed-form chordal $L_2$ SVD projection, barycentric contraction, and $\mathbb{Z}_2$-mirror equivariance. MaGA scales smoothly with the augmentation factor $K$ to surpass intricate manifold models on challenging benchmarks while retaining single-pass inference. \textbf{(2) Geometric \& Statistical Attribution:} Through tangent-space analysis, operator ablations, and compute-matched controls, we demonstrate that MaGA's effectiveness stems from isotropic orthogonal projection, symmetry-preserving uniform aggregation, and explicit gradient variance suppression. \textbf{(3) Broad Empirical Dominance:} Across four diverse benchmarks covering 3D head pose and object orientation estimation, MaGA consistently outperforms specialized SOTA approaches without adding test-time latency.

\section{Related Work}

\subsection{Rotation Representation and Modeling}  
Parameterizing 3D rotations for neural network regression requires overcoming topological discontinuities such as Euler gimbal lock and quaternion antipodal ambiguity. Continuous Euclidean embeddings—most notably 6D representations paired with Gram-Schmidt orthogonalization \cite{zhou2019continuity} or closed-form SVD projection \cite{levinson2020analysis}—alongside keypoint and cross-view embeddings \cite{zhou2018starmap, esteves2019cross}, offer clean differentiability and scalability. However, single-branch deterministic regressors remain sensitive to input perturbations. To explicitly capture orientation geometry and uncertainty, another line of work models spherical regression \cite{liao2019spherical}, directional probability distributions—including Bingham \cite{gilitschenski2019deep}, Matrix Fisher \cite{mohlin2020probabilistic}, rotation Laplace \cite{yin2023a, yin2025towards}, and smooth belief representations \cite{peretroukhin2020a}—as well as implicit energy landscapes \cite{murphy2021implicit}, discrete normalizing flows \cite{liu2023delving}, projective manifold gradients \cite{chen2022projective}, and spherical harmonic or Wigner-$D$ equivariant architectures \cite{klee2023image, howell2023equivariant, lee20243d, scarvelis2025symmetry}. Alternative paradigms bypass direct manifold regression via hybrid classification-regression \cite{mahendran2018a} or render-and-compare contrastive matching against 3D shape priors \cite{xiao2019pose, xiao2021posecontrast, wang2021nemo, wang2023voge}. While expressive, these specialized formulations often incur partition-function instability, or reliance on CAD models. In contrast, MaGA retains the simplicity of standard 6D representations while eliminating perturbation sensitivity through training-time manifold aggregation.

\subsection{Multiple Rotation Averaging}  
Geometric averaging on $\mathcal{SO}(3)$ has deep roots in Riemannian optimization \cite{moakher2002means, hartley2013rotation}, with recent extensions enabling backpropagation through iterative Fréchet mean solvers \cite{lou2020differentiating, chakraborty2020manifoldnet}. In 3D vision, Multiple Rotation Averaging (MRA) synchronizes relative rotations across multi-camera view graphs for Structure-from-Motion and multi-view 6D object pose fusion \cite{chatterjee2013efficient, chatterjee2017robust, purkait2020neurora, labbe2020cosypose, lee2022hara}. Unlike MRA, which fuses distinct spatial viewpoints at test time, MaGA aggregates stochastic augmented views of a single training image. Methodologically, MaGA also connects to group-equivariant networks \cite{cohen2016group, weiler2019general}, chirality-aware pose symmetry \cite{yeh2019chirality}, and orbit/frame averaging \cite{puny2022frame, dym2024equivariant}. Whereas frame averaging evaluates group orbits during inference and inflates runtime latency, MaGA enforces $\mathbb{Z}_2$-mirror reflection equivariance alongside appearance invariance strictly during training. Finally, our tripartite objective draws inspiration from multi-augmentation consistency regularization in semi-supervised recognition \cite{laine2017temporal, tarvainen2017mean, berthelot2019mixmatch, berthelot2020remixmatch, sohn2020fixmatch, yang2023revisiting, zhou2024boosting} and viewpoint learning \cite{mustikovela2020self, mariotti2021viewnet, wang2021neural, yin2022fishermatch, li2026hacmatch}, modern perturbation strategies \cite{devries2017improved, zhang2018mixup, yun2019cutmix, cubuk2020randaugment, han2022you, kupyn2024dataset}, and center-based compactness losses \cite{wen2016discriminative}, uniquely adapting them to closed-form chordal $\mathcal{SO}(3)$ barycenters for single-pass inference.

\subsection{Application of 3D Rotation Estimation} 
Reliable $\mathcal{SO}(3)$ estimation underpins diverse downstream domains. In 3D head pose estimation, methods have evolved from quaternion, vector, and 6-DoF facial alignment regressors \cite{hsu2018quatnet, liu2021mfdnet, cao2021vector, albiero2021img2pose} to full-range unconstrained modeling \cite{hempel20226d, hempel2024toward, zhou2023directmhp, zhou2025semi}. In 6-DoF object pose estimation, approaches span direct RGB and point-cloud regression \cite{xiang2018posecnn, sundermeyer2018implicit, gao20206d, zhang2021pose} to category-level unseen-object generalization \cite{lin2023vinet, wen2024foundationpose, ousalah2026cov2pose}. The orientation of the human body \cite{wu2020mebow, liu2024joint} and ordinary objects \cite{wang2025er, wang2026orient, koleilat2026coro} is also being extensively studied. More recently, $\mathcal{SO}(3)$ and $\mathbf{SE}(3)$ rotation modeling have become central to visuomotor robotic manipulation policies \cite{chi2025diffusion, yang2024equibot, wang2024equivariant, hu20253d, zhang2026canonical, zhu2025se3, zhu2026equact}. Rather than relying on task-specific priors such as landmarks, 3D object meshes, or point-cloud encoders, MaGA provides a task-agnostic training paradigm that generalizes seamlessly across both head pose and object rotation benchmarks.

\section{Methodology}\label{method}
We present MaGA, a plug-and-play training framework designed to suppress tangent-space estimation variance when regressing 3D rotations on $\mathcal{SO}(3)$. As shown in Figure~\ref{fig:framework}, MaGA operates on standard continuous 6D rotation representations, aggregates $K$ perturbed and $\mathbb{Z}_2$-reflected views via a closed-form differentiable chordal $L_2$ barycenter during training, and distills this multi-branch consensus into a single-pass regressor for zero-overhead inference.

\subsection{Preliminaries: Continuous 6D Representation and Chordal Metric on $\mathcal{SO}(3)$}
Let $I \in \mathbb{R}^{H \times W \times 3}$ denote an input RGB image paired with a ground-truth rotation matrix $R_{\text{gt}} \in \mathcal{SO}(3) = \{R \in \mathbb{R}^{3 \times 3} \mid R^\top R = I_3, \det(R) = 1\}$. To avoid the topological discontinuities of Euler angles and the antipodal sign ambiguity of unit quaternions, we parameterize a shared-weight neural backbone $f_\theta: \mathbb{R}^{H \times W \times 3} \to \mathbb{R}^6$ to output a continuous 6D vector $\mathbf{v} = [\mathbf{a}; \mathbf{b}] \in \mathbb{R}^6$, where $\mathbf{a}, \mathbf{b} \in \mathbb{R}^3$ \cite{zhou2019continuity, peretroukhin2020a, bregier2021deep}. A deterministic mapping $\Pi_{\mathcal{SO}(3)}: \mathbb{R}^6 \to \text{SO}(3)$ projects $\mathbf{v}$ onto the manifold via %
\begin{equation}
	\mathbf{e}_1 = \frac{\mathbf{a}}{\Vert{}\mathbf{a}\Vert{}_2}, \; 
	\mathbf{e}_2 = \frac{\mathbf{b} - (\mathbf{e}_1^\top \mathbf{b})\mathbf{e}_1}{\Vert{}\mathbf{b} - (\mathbf{e}_1^\top \mathbf{b})\mathbf{e}_1\Vert{}_2}, \; 
	\mathbf{e}_3 = \mathbf{e}_1 \times \mathbf{e}_2,
	\label{eqnA}
\end{equation}
forming $R = \Pi_{\mathcal{SO}(3)}(\mathbf{v}) = [\mathbf{e}_1, \mathbf{e}_2, \mathbf{e}_3] \in \mathcal{SO}(3)$.

To measure discrepancies on $\mathcal{SO}(3)$, we adopt the extrinsic chordal distance induced by embedding $\mathcal{SO}(3)$ into the ambient Euclidean space $\mathbb{R}^{3 \times 3}$:
\begin{equation}
\begin{aligned}
	& d_{\text{chord}}(R_1, R_2) = \Vert{}R_1 - R_2\Vert{}_F = \\
	& \quad \sqrt{6 - 2\,\mathrm{tr}(R_1^\top R_2)} = 2\sqrt{2}\sin\!\left(\frac{\vartheta}{2}\right),
	\label{eqnB}
\end{aligned}
\end{equation}
where $\vartheta = \arccos \left(\frac{\mathrm{tr}(R_1^\top R_2) - 1}{2}\right) \in [0, \pi]$ is the intrinsic geodesic angle between $R_1$ and $R_2$. Because $d_{\text{chord}}^2(R_1, R_2) \\= 6 - 2\,\mathrm{tr}(R_1^\top R_2)$ is strictly monotonic with $\vartheta$ and smooth everywhere on $\mathcal{SO}(3)$, it provides clean, bounded gradients free from the boundary singularities of $\arccos(\cdot)$ near $\vartheta = 0$ or $\vartheta = \pi$ \cite{levinson2020analysis, chen2022projective}.

\subsection{$\mathbb{Z}_2$-Mirror Equivariant and Perturbation-Invariant Augmentation}\label{sec:3.2}
During training, each input image $I$ is transformed into $K$ stochastic views $\{I_k = \mathcal{T}_k(I)\}_{k=1}^K$ via composite operators $\mathcal{T}_k = \mathcal{T}_{\text{app}}^{(k)} \circ \mathcal{T}_{\text{flip}}^{(k)}$ spanning two distinct symmetry classes:

\textbf{Perturbation Invariance ($\mathcal{T}_{\text{app}}^{(k)}$):}
Appearance and non-rotational spatial perturbations—including photometric jitter, random erasing/cutout, and mild scale-translation crops \cite{devries2017improved, cubuk2020randaugment}—alter pixel statistics without changing the underlying 3D orientation of the target object or head. Thus, the ground-truth rotation remains invariant under $\mathcal{T}_{\text{app}}^{(k)}$.

\textbf{$\mathbb{Z}_2$-Mirror Reflection Equivariance ($\mathcal{T}_{\text{flip}}^{(k)}$):}
With probability $p = 0.5$, we apply a horizontal image reflection $\sigma_x$, generating the discrete reflection group $\mathbb{Z}_2 = \{e, \sigma_x\}$ (where $e$ is the identity). Under standard camera coordinates ($X$-right, $Y$-down, $Z$-forward), horizontal mirroring $(u, v) \mapsto (-u, v)$ corresponds to a 3D planar reflection across the $YZ$-plane represented by $M_x = \mathrm{diag}(-1, 1, 1) \in \mathrm{O}(3) \setminus \mathcal{SO}(3)$ with $\det(M_x) = -1$. To preserve the right-handedness of the local object coordinate frame \cite{yeh2019chirality}, the 3D rotation transforms under group conjugation as $R_{\text{flip}} = M_x R_{\text{gt}} M_x$. Since $M_x^\top M_x = I_3$ and $\det(M_x R_{\text{gt}} M_x)\!=\!(-1)(+1)(-1)\!=\!+1$, $R_{\text{flip}}$ remains strictly within $\mathcal{SO}(3)$ (\cite{cohen2016group, puny2022frame} geometrically negating yaw and roll while preserving pitch).

Feeding $\{I_k\}_{k=1}^K$ through the shared backbone yields raw predictions $R_k = \Pi_{\mathcal{SO}(3)}(f_\theta(I_k))$. Before manifold aggregation, we align all branches into the canonical orientation space by applying the inverse $\mathbb{Z}_2$ conjugation ($M_x^{-1} = M_x$) to reflected branches:
\begin{equation}
	\tilde{R}_k = \begin{cases} M_x R_k M_x, & \text{if } \mathcal{T}_{\text{flip}}^{(k)} = \sigma_x, \\ R_k, & \text{if } \mathcal{T}_{\text{flip}}^{(k)} = e. \end{cases}
	\label{eqnC}
\end{equation}
Consequently, all canonical predictions $\{\tilde{R}_k\}_{k=1}^K$ estimate the shared target $R_{\text{gt}}$.

\textbf{Extension to In-Plane $\mathcal{SO}(2)$ Rotations.} In principle, our group-aligned augmentation scheme extends naturally to in-plane image rotations $\phi \in \mathcal{SO}(2)$ around the camera optical axis \cite{weiler2019general, lin2023vinet}: rotating the 2D image by $\phi$ transforms the 3D orientation as $R_{\text{rot}} = R_z(\phi) R_{\text{gt}}$, which can be aligned back to the canonical frame via $\tilde{R}_k = R_z(-\phi) R_k$ prior to averaging. In practice, however, rotating rectangular RGB images introduces boundary padding and bilinear interpolation artifacts that distort fine local appearance cues, while standard head and object benchmarks already exhibit rich natural roll diversity \cite{zhu2016face, martyniuk2022dad}. We therefore omit synthetic in-plane rotations and rely on artifact-free photometric perturbations and exact $\mathbb{Z}_2$ reflections.

\subsection{Differentiable Chordal $L_2$ Manifold Averaging}
Given the canonical prediction set $\{\tilde{R}_k\}_{k=1}^K \subset \mathcal{SO}(3)$, naive element-wise averaging $M = \frac{1}{K}\sum_{k=1}^K \tilde{R}_k$ departs from the curved manifold ($M^\top M \neq I_3$). Instead, we define the fused estimate $\bar{R} \in \mathcal{SO}(3)$ as the chordal $L_2$ barycenter \cite{moakher2002means, markley2007averaging, hartley2013rotation}, which minimizes the sum of squared chordal distances to all branches:
\begin{equation}
	\bar{R} = \arg\min_{R \in \mathcal{SO}(3)} \sum\nolimits_{k=1}^{K} \Vert{}\tilde{R}_k - R\Vert{}_F^2.
	\label{eqnD}
\end{equation}
Expanding the squared Frobenius norm yields
\begin{equation}
	\sum\nolimits_{k=1}^{K} \Vert{}\tilde{R}_k - R\Vert{}_F^2 = 6K - 2K\,\mathrm{tr}(R^\top M),
	\label{eqnE}
\end{equation}
reducing the constrained optimization problem to maximizing $\mathrm{tr}(R^\top M)$ over $\mathcal{SO}(3)$ (the special orthogonal Procrustes problem \cite{moakher2002means}). Let $M = U \Sigma V^\top$ be the SVD of the ambient matrix mean, where $U, V \in \mathrm{O}(3)$ and $\Sigma = \mathrm{diag}(\sigma_1, \sigma_2, \sigma_3)$ with $\sigma_1 \ge \sigma_2 \ge \sigma_3 \ge 0$. Whenever $\sigma_2 + \sigma_3 \neq 0$, the unique global minimizer admits the closed-form solution \cite{levinson2020analysis, bregier2021deep}:
\begin{equation}
	\bar{R} = U\,\mathrm{diag}\!\left(1, 1, \det(U V^\top)\right) V^\top.
	\label{eqnF}
\end{equation}
Unlike intrinsic geodesic Fréchet means \cite{hartley2013rotation, lou2020differentiating, chakraborty2020manifoldnet}, which require iterative Riemannian gradient updates with repeated exponential and logarithmic maps, $\bar{R}$ is computed in closed form via a single $3 \times 3$ SVD.

\textbf{Numerical Stability in Backpropagation.} During analytical SVD differentiation \cite{ionescu2015matrix, levinson2020analysis, bregier2021deep}, gradient terms contain inverse spectral gaps $(\sigma_i^2 - \sigma_j^2)^{-1}$ for $i \neq j$. In early training iterations, severe disagreement among augmented views can push $M$ toward singular-value degeneracy ($\sigma_i \approx \sigma_j$), risking gradient explosion. We stabilize the backward pass by clamping small spectral gaps, replacing $(\sigma_i^2 - \sigma_j^2)^{-1}$ with $\mathrm{sign}(\sigma_i^2 - \sigma_j^2) / \max(\vert{}\sigma_i^2 - \sigma_j^2\vert{}, \epsilon)$ where $\epsilon = 10^{-6}$, guaranteeing smooth end-to-end optimization.

\textbf{Comparison with Complex Manifold Formulations.} By pairing standard 6D embeddings with closed-form chordal SVD averaging, MaGA avoids the computational and numerical bottlenecks of previous intricate manifold parameterizations \cite{mohlin2020probabilistic, murphy2021implicit, yin2023a, yin2025towards, liu2023delving, klee2023image, howell2023equivariant, lee20243d, scarvelis2025symmetry}. Rather than approximating intractable normalizing constants (e.g., hypergeometric or Bessel partition functions) or binding the network to specialized harmonic layers, MaGA acts as a clean, architecture-agnostic regularizer that scales effortlessly with $K$ across diverse $\mathcal{SO}(3)$ regression tasks.

\subsection{Tripartite Objective and Theoretical Analysis}
We train $f_\theta$ using a tripartite objective that couples barycentric fusion, inter-branch contraction, and branch-level equivariant anchoring \cite{yeh2019chirality, puny2022frame}:
\begin{equation}
\begin{aligned}
	\mathcal{L}_{\text{MaGA}} & = \mathcal{L}_{\text{fusion}} + \lambda_1 \mathcal{L}_{\text{compact}} + \lambda_2 \mathcal{L}_{\text{equiv}} \\
	& = \Vert{}\bar{R} - R_{\text{gt}}\Vert{}_F^2 + \lambda_1 \frac{1}{K}\sum\nolimits_{k=1}^{K} \Vert{}\tilde{R}_k - \bar{R}\Vert{}_F^2 \\
	& \quad + \lambda_2 \frac{1}{K}\sum\nolimits_{k=1}^{K} \Vert{}\tilde{R}_k - R_{\text{gt}}\Vert{}_F^2,
	\label{eqnG}
\end{aligned}
\end{equation}
where $\lambda_1, \lambda_2 \ge 0$ balance two regularization loss terms. Specifically, $\mathcal{L}_{\text{fusion}}$ supervises the denoised manifold barycenter $\bar{R}$ against $R_{\text{gt}}$; $\mathcal{L}_{\text{compact}}$ contracts individual predictions $\tilde{R}_k$ toward $\bar{R}$, suppressing tangent-space dispersion and distilling multi-branch consensus into the backbone; and $\mathcal{L}_{\text{equiv}}$ anchors each branch (including $\mathbb{Z}_2$-conjugated mirror views) directly to $R_{\text{gt}}$ to prevent collective barycenter drift early in training.

To formalize the optimization behavior of MaGA, we express each canonical prediction around $R_{\text{gt}}$ via first-order tangent perturbation $\tilde{R}_k = R_{\text{gt}} \exp([\boldsymbol{\eta}_k]_\times)$ \cite{hartley2013rotation, zhang2021pose}, where $[\cdot]_\times: \mathbb{R}^3 \to \mathfrak{so}(3)$ maps a vector to a skew-symmetric matrix and $\boldsymbol{\eta}_k \in \mathbb{R}^3$ denotes zero-mean perturbation noise with $\mathbb{E}[\boldsymbol{\eta}_k] = \mathbf{0}$ and covariance $\mathrm{Cov}(\boldsymbol{\eta}_k) = \Sigma_\eta$.

\begin{proposition}
\textbf{Tangent-Space Variance Reduction and Uniform Weight Optimality.}
Let $\bar{R}(\mathbf{w})$ denote the weighted chordal $L_2$ barycenter of $\{\tilde{R}_k\}_{k=1}^K$ with simplex weights $\mathbf{w} = (w_1, \dots, w_K) \in \Delta^{K-1}$ ($\sum_{k=1}^K w_k = 1, w_k \ge 0$). Under first-order tangent-space expansion around $R_{\text{gt}}$, the expected squared geodesic error satisfies
\begin{equation*}\small
	\mathbb{E}\!\left[\left\Vert{}\log\!\left(R_{\text{gt}}^\top \bar{R}(\mathbf{w})\right)\right\Vert{}_2^2\right] = \left(\sum_{k=1}^{K} w_k^2\right)\mathrm{tr}(\Sigma_\eta) + \mathcal{O}\!\left(\mathbb{E}[\Vert{}\boldsymbol{\eta}\Vert{}_2^3]\right).
\end{equation*}
For independent and identically distributed (i.i.d.) unbiased augmentations, uniform weighting $w_k = 1/K$ uniquely minimizes the leading variance bound, achieving a $1/K$ reduction factor ($\min_{\mathbf{w} \in \Delta^{K-1}} \sum_{k=1}^K w_k^2 = 1/K$).
\label{propA}
\end{proposition}

Proposition~\ref{propA} (proof in Appendix~\ref{app:proofs}) explains two crucial empirical properties of MaGA. First, scaling $K$ on noisy, complex datasets smoothly lowers estimator variance. Second, introducing learnable attention weights $w_k(\mathbf{x})$ breaks symmetry across \textit{i.i.d.} perturbations, inducing branch weight collapse ($\sum_{k=1}^K w_k^2 \to 1$) that degrades performance back toward a single-branch model.

\begin{proposition}
\textbf{Isotropic Orthogonal Projection vs. Gram-Schmidt Bias.}
Given canonical predictions $\{\tilde{R}_k\}_{k=1}^K$ with ambient mean $M = \frac{1}{K}\sum_{k=1}^K \tilde{R}_k$ and 6D Euclidean mean $\bar{\mathbf{v}} = \frac{1}{K}\sum_{k=1}^K \mathbf{v}_k = [\bar{\mathbf{a}}; \bar{\mathbf{b}}]$, Gram-Schmidt orthogonalization $\Pi_{\mathcal{SO}(3)}(\bar{\mathbf{v}})$ leaves the first column axis $\bar{\mathbf{a}}/\Vert{}\bar{\mathbf{a}}\Vert{}_2$ unadjusted and forces all orthogonality corrections onto the second axis $\bar{\mathbf{b}}$. In contrast, the chordal SVD barycenter $\bar{R} = \arg\min_{R \in \mathcal{SO}(3)} \Vert{}R - M\Vert{}_F^2$ distributes angular corrections isotropically across all orthonormal basis vectors.
\label{propB}
\end{proposition}

Consequently, averaging on $\mathcal{SO}(3)$ via chordal SVD avoids the coordinate-dependent primary-axis bias inherent to averaging 6D vectors before Gram-Schmidt orthogonalization.

\subsection{Training-Time Scaling vs. Single-Pass Inference}
During training, the $K$ augmented views are folded directly into the mini-batch axis ($B \times K$) for parallel evaluation through $f_\theta$. Because the SVD projection acts solely on $3 \times 3$ matrices, its computational cost is negligible (less than $0.1\%$ of backbone FLOPs), allowing $K$ to be scaled effortlessly on challenging datasets. At test time, both the augmentation pipeline and the manifold averaging layer are discarded. Given a raw test image $I_{\text{test}}$, MaGA executes a single unaugmented forward pass ($K=1$):
\begin{equation}
	\hat{R}_{\text{test}} = \Pi_{\mathcal{SO}(3)}\!\left(f_\theta(I_{\text{test}})\right),
	\label{eqnH}
\end{equation}
achieving full robustness gains with zero additional inference parameters or latency.

\section{Experiments}
We evaluate MaGA across four popular benchmarks with increasing sample scale, visual diversity, and angular support—progressing from near-frontal head poses to unconstrained head and category-agnostic object orientations. 

\begin{table*}[t] \scriptsize 
	\centering
	\caption{Comparison with state-of-the-art methods on \textbf{BIWI} (70/30 intra-domain protocol) and \textbf{300W-LP $\rightarrow$ AFLW2000} (cross-domain protocol). Extra means additional annotations (e.g., Landmarks (LMs) or 3D Morphable Model (3DMM)). The marker $\dag$ indicates using additional labeled training data. The best and second-best results are highlighted in \textcolor{red}{red} and \textcolor{blue}{blue}, respectively.}
	\vspace{-5pt}
	\label{tab:hpe_main}
	\setlength{\tabcolsep}{8pt}
	\begin{tabular}{l|cc|cccc|cccc}
	\Xhline{1.2pt}
	\multirow{2}{*}{\textbf{Method}} & \multirow{2}{*}{\textbf{Reference}} & \multirow{2}{*}{\textbf{Extra}} & \multicolumn{4}{c|}{\textbf{BIWI (Intra-Domain MAE $\downarrow$)}} & \multicolumn{4}{c}{\textbf{AFLW2000 (Cross-Domain MAE $\downarrow$)}} \\
	~ & ~ & ~ & Pitch & Yaw & Roll & \textbf{Avg} & Pitch & Yaw & Roll & \textbf{Avg} \\
	\Xhline{1.2pt}
	HopeNet \cite{ruiz2018fine} & CVPRW'18 & No & 3.39 & 3.29 & 3.00 & 3.23 & 6.56 & 6.47 & 5.44 & 6.16 \\
	QuatNet \cite{hsu2018quatnet} & TMM'18 & No & 5.49 & 4.01 & 2.93 & 4.14 & 5.62 & 3.97 & 3.92 & 4.50 \\
	FSA-Net \cite{yang2019fsa} & CVPR'19 & No & 4.29 & 2.89 & 3.60 & 3.60 & 6.08 & 4.50 & 4.64 & 5.07 \\
	WHENet \cite{zhou2020whenet} & BMVC'20 & No & 4.39 & 3.99 & 3.06 & 3.81 & 5.75 & 4.44 & 4.31 & 4.83 \\
	FDN \cite{zhang2020fdn} & AAAI'20 & No & 3.98 & 3.00 & 2.88 & 3.29 & 5.61 & 3.78 & 3.88 & 4.42 \\
	MNN \cite{valle2020multi} & TPAMI'20 & LMs & 4.61 & 3.98 & 2.39 & 3.66 & 4.69 & 3.34 & 3.48 & 3.83 \\
	MFDNet \cite{liu2021mfdnet} & TMM'21 & No & 4.68 & 3.40 & 2.77 & 3.62 & 5.16 & 4.30 & 3.69 & 4.38 \\
	Img2Pose \cite{albiero2021img2pose} & CVPR'21 & LMs & 3.55 & 4.57 & 3.24 & 3.79 & 5.03 & 3.43 & 3.28 & 3.91 \\
	SynergyNet \cite{wu2021synergy} & 3DV'21 & 3DMM & --- & --- & --- & --- & \textcolor{blue}{4.09} & 3.42 & 2.55 & 3.35 \\
	6DRepNet \cite{hempel20226d} & ICIP'22 & No & 2.92 & 2.69 & 2.36 & 2.66 & 4.91 & 3.63 & 3.37 & 3.97 \\
	DAD-3DNet \cite{martyniuk2022dad}$\dag$ & CVPR'22 & 3DMM & 5.24 & 3.79 & 2.92 & 3.98 & 4.76 & 3.08 & 3.15 & 3.66 \\
	TokenHPE \cite{zhang2023tokenhpe} & CVPR'23 & No & 3.01 & 2.28 & \textcolor{red}{2.01} & 2.49 & 5.54 & 4.36 & 4.08 & 4.66 \\
	DSFNet-f \cite{li2023dsfnet}$\dag$ & CVPR'23 & 3DMM & --- & --- & --- & --- & 4.28 & \textcolor{red}{2.65} & 2.82 & \textcolor{blue}{3.25} \\
	HeadDiff \cite{wang2024headdiff} & TIP'24 & No & 4.20 & 3.47 & 2.71 & 3.46 & 4.55 & 3.15 & 3.03 & 3.57 \\
	6DRepNet360 \cite{hempel2024toward} & TIP'24 & No & 3.87 & 3.37 & 2.93 & 3.39 & 5.52 & 3.73 & 3.53 & 4.26 \\
	SemiUHPE \cite{zhou2025semi}$\dag$ & TPAMI'25 & No & --- & --- & --- & --- & 4.39 & 2.79 & 2.77 & 3.31 \\
	\hline
	Baseline (DINOv3-S, $K=1$) & --- & No & 2.84 & 2.43 & 2.42 & 2.56 & 4.43 & 2.94 & 2.92 & 3.43 \\
	Baseline (DINOv3-B, $K=1$) & --- & No & 2.75 & 2.13 & 2.31 & 2.40 & 4.36 & 3.05 & 2.81 & 3.41 \\
	\textbf{MaGA (DINOv3-S, $K=4$)} & --- & No & \textcolor{blue}{2.62} & \textcolor{red}{1.99} & 2.25 & \textcolor{blue}{2.29} & 
		4.21 & 2.85 & \textcolor{blue}{2.70} & \textcolor{blue}{3.25} \\
	\textbf{MaGA (DINOv3-B, $K=4$)} & --- & No & \textcolor{red}{2.43} & \textcolor{blue}{2.03} & \textcolor{blue}{2.23} & \textcolor{red}{2.23} & 
		\textcolor{red}{4.07} & \textcolor{blue}{2.80} & \textcolor{red}{2.48} & \textcolor{red}{3.12} \\
	\Xhline{1.2pt}
	\end{tabular}
	\vspace{-10pt}
\end{table*}

\subsection{Experimental Setup and Implementation Details}  

\subsubsection{Benchmarks and Evaluation Protocols}
\textbf{BIWI \cite{fanelli2013random} (Intra-Domain Constrained HPE):} Comprises 24 videos of 20 subjects ($\sim$15,000 frames) captured in a controlled lab setting with yaw angles spanning $(-75^\circ, 75^\circ)$. Following FSA-Net \cite{yang2019fsa}, we adopt the 70\%/30\% train–test split and report Euler angle Mean Absolute Error (MAE) across yaw, pitch, and roll converted from the predicted rotation matrix.

\textbf{300W-LP\&AFLW2000 \cite{zhu2016face} (Cross-Domain Large-Pose HPE):} Models are trained on 300W-LP (with 61,225 synthetic face images expanded to 122,450 via horizontal flipping, covering yaw angles within $(-99^\circ, 99^\circ)$) and evaluated directly on 2,000 real-world images of AFLW2000 under diverse illumination and expression variations, reporting Euler angle MAE.

\textbf{DAD-3DHeads \cite{martyniuk2022dad} (Unconstrained Full-Range HPE):} Features 44,898 in-the-wild images (37,840 train, 4,312 val, 2,746 test) annotated with FLAME \cite{li2017learning} 3D head meshes across 39\% frontal, 52\% profile, and 9\% atypical/extreme viewpoints. Following the official protocol, we report the mean relative geodesic angle (in degrees) on both the validation and test sets.

\textbf{Pascal3D+ \cite{xiang2014beyond} (Category-Agnostic Full-$\mathcal{SO}(3)$ Object Rotation):} Covers 12 rigid object categories (2K–4K images per class from Pascal VOC and ImageNet) with unconstrained full-$\mathcal{SO}(3)$ annotations. Following standard practice \cite{mohlin2020probabilistic}, we train a single category-agnostic regressor on ImageNet-train and Pascal-trainval, and evaluate on ImageNet-val using the mean of per-category median geodesic errors ($\text{MedErr}$, in degrees) alongside accuracy threshold $\text{Acc}@30^\circ$.

\subsubsection{Backbones and Training Protocol}
For 3D head pose estimation, we evaluate MaGA primarily on modern vision foundation backbones—DINOv3 \cite{oriane2026dinov3}—while also benchmarking RepVGG \cite{ding2021repvgg} and EfficientNetV2 \cite{tan2021efficientnetv2} for direct architectural parity with 6DRepNet \cite{hempel20226d} and SemiUHPE \cite{zhou2025semi}. For Pascal3D+, we use ResNet-50 \cite{he2016deep} to match prior object rotation baselines. Unless otherwise noted, all models are trained with Adam at a constant learning rate of $1 \times 10^{-4}$ and batch size 32 for 30, 30, 50, and 300 epochs on BIWI, 300W-LP, DAD-3DHeads, and Pascal3D+, respectively, selecting the best validation checkpoint. Based on saturation analysis, we set $K = 4$ in all main experiments and perform single-pass unaugmented inference at test time.

\subsection{Main Results on 3D Head Pose Estimation and Object Rotation Regression}

\textbf{Near-Frontal and Cross-Domain Head Pose (BIWI \& AFLW2000).}
Table~\ref{tab:hpe_main} compares MaGA against representative Euler, quaternion, probabilistic, and 6D regression baselines on BIWI and AFLW2000. On the constrained BIWI benchmark, where existing methods already approach saturation, MaGA consistently reduces average MAE across both DINOv3-S and DINOv3-B backbones. Under the more challenging cross-domain transfer from synthetic 300W-LP to real-world AFLW2000, MaGA yields larger relative reductions in pitch, yaw, and roll errors, outperforming specialized probabilistic, transformer-based, and semi-supervised HPE architectures while keeping inference parameters and latency identical to the $K=1$ baseline.

\begin{table}[t]\scriptsize 
	\centering
	\caption{Full-range 3D HPE results on \textbf{DAD-3DHeads} (Frobenius norm $\|\mathbf{I}\!-\!\mathbf{R}_1\mathbf{R}_2^T\|_F$ and geodesic distance in degrees $^\circ$).}
	\vspace{-5pt}
	\label{tab:dad}
	\setlength{\tabcolsep}{2pt}
	\begin{tabular}{l|cc|cc}
	\Xhline{1.2pt}
	\multirow{2}{*}{\textbf{Method}} & \multicolumn{2}{c|}{\textbf{Val Set ($\downarrow$)}} & \multicolumn{2}{c}{\textbf{Test Set ($\downarrow$)}} \\
	~ & F-norm & Geo. Dist. &  F-norm & Geo. Dist. \\
	\Xhline{1.2pt}
	Img2Pose \cite{albiero2021img2pose} & --- & --- & 0.226 & 9.122 \\
	DAD-3DNet \cite{martyniuk2022dad} & 0.130 & 5.456 & 0.138 & 5.360 \\
	6DRepNet \cite{hempel20226d} & 0.128 & 5.321 & 0.134 & 5.020 \\
	6DRepNet360 \cite{hempel2024toward} & 0.121 & 4.993 & 0.125 & 4.728 \\
	SemiUHPE \cite{zhou2025semi}$\dag$ & \textcolor{blue}{0.112} & \textcolor{blue}{4.636} & 0.124 & \textcolor{blue}{4.636} \\
	\hline
	Baseline (DINOv3-S, $K=1$) & 0.125 & 5.174 & 0.126 & 5.168 \\
	Baseline (DINOv3-B, $K=1$) & 0.118 & 4.849 & 0.123 & 5.106 \\
	\textbf{MaGA (DINOv3-S, $K=4$)} & 0.113 & 4.657 & \textcolor{blue}{0.115} & 4.770 \\
	\textbf{MaGA (DINOv3-B, $K=4$)} & \textcolor{red}{0.106} & \textcolor{red}{4.357} & \textcolor{red}{0.111} & \textcolor{red}{4.556} \\
	\Xhline{1.2pt}
	\end{tabular}
	\vspace{-5pt}
\end{table}

\begin{table}[t]\scriptsize 
	\centering
	\caption{Category-agnostic full-$\text{SO}(3)$ object rotation results on \textbf{Pascal3D+} (ResNet-50 backbone). Best results are in \textbf{bold}.}
	\vspace{-5pt}
	\label{tab:pascal}
	\setlength{\tabcolsep}{4pt}
	\begin{tabular}{l|c|cc}
	\Xhline{1.2pt}
	\textbf{Method} & \textbf{Reference} & \textbf{MedErr $\downarrow$} &\textbf{Acc@30 $\uparrow$} \\
	\Xhline{1.2pt}
	StarMap \cite{zhou2018starmap} & ECCV'18 & 12.8 & 0.822 \\
	PoseFromShape \cite{xiao2019pose} & BMVC'19 & 10.3 & 0.830 \\
	Matrix Fisher \cite{mohlin2020probabilistic} & NeurIPS'20 & 8.8 & 0.905 \\
	Implicit-PDF \cite{murphy2021implicit} & ICML'21 & 8.7 & 0.908 \\
	PoseContrast \cite{xiao2021posecontrast} & 3DV'21 & 9.6 & 0.850 \\
	NeMo \cite{wang2021nemo} & ICLR'21 & 8.2 & 0.867 \\
	Rotation Laplace \cite{yin2023a} & ICLR'23 & 8.5 & 0.907 \\
	\hline
	Baseline (6D + SVD, $K=1$) & --- & 8.8 & 0.904 \\
	\textbf{MaGA ($K=2 \rightarrow 1$)} & --- & 8.7 & 0.906 \\
	\textbf{MaGA ($K=3 \rightarrow 1$)} & --- & 8.0 & 0.915 \\
	\textbf{MaGA ($K=4 \rightarrow 1$)} & --- & \textbf{7.7} & \textbf{0.916} \\
	\Xhline{1.2pt}
	\end{tabular}
	\vspace{-15pt}
\end{table}

\textbf{Unconstrained Full-Range Head and Object Rotation (DAD-3DHeads \& Pascal3D+).}
As angular coverage expands to the full $\mathcal{SO}(3)$ manifold on DAD-3DHeads (Table~\ref{tab:dad}) and category-agnostic Pascal3D+ (Table~\ref{tab:pascal}), single-branch regressors suffer severe tangent-space variance under heavy occlusion, profile views, and inter-class shape ambiguity. MaGA delivers pronounced improvements on both benchmarks: on DAD-3DHeads, it establishes new SOTA geodesic accuracy across both validation and test splits; on Pascal3D+, a standard ResNet-50 trained with MaGA surpasses many specialized directional-distribution and energy-based models (including Matrix Fisher, Implicit-PDF, and Rotation Laplace) as well as some render-and-compare methods (such as PoseContrast and NeMo), demonstrating that simple 6D embeddings paired with closed-form chordal aggregation generalize across distinct visual domains without task-specific architectural priors.

\begin{table}[t]\scriptsize 
	\centering
	\caption{Compute-matched control experiments ($K=4$) on \textbf{BIWI} and \textbf{DAD-3DHeads} (Geodesic Error). Simply scaling training epochs or batch size by $K\times$ fails to replicate MaGA's gains.}
	\vspace{-5pt}
	\label{tab:compute_control}
	\setlength{\tabcolsep}{4pt}
	\begin{tabular}{l|c|cc}
	\Xhline{1.2pt}
	\multirow{2}{*}{\textbf{Training Regime}} & \multicolumn{1}{c|}{\textbf{BIWI}} & \multicolumn{2}{c}{\textbf{DAD-3DHeads}} \\
	 & MAE & Val Set & Test Set \\
	\Xhline{1.2pt}
	Baseline (DINOv3-S, $1\times$ Epochs, $1\times$ Batch) & 2.561 & 5.174 & 5.168 \\
	Baseline (DINOv3-S, $4\times$ Epochs, $1\times$ Batch) & 2.377 & 4.825 & 4.971 \\
	Baseline (DINOv3-S, $1\times$ Epochs, $4\times$ Batch) & 2.663 & 4.895 & 5.066 \\
	\hline
	\textbf{MaGA (DINOv3-S, $K=4$)}, seed 0 & 2.289 & \textbf{4.657} & 4.770 \\
	\textbf{MaGA (DINOv3-S, $K=4$)}, seed 1 & \textbf{2.263} & \textbf{4.657} & \textbf{4.758} \\
	\textbf{MaGA (DINOv3-S, $K=4$)}, seed 2 & 2.298 & 4.675 & 4.776 \\
	\Xhline{1.2pt}
	\end{tabular}
	\vspace{-5pt}
\end{table}

\begin{figure}[t]
	\centering
	\includegraphics[width=\linewidth]{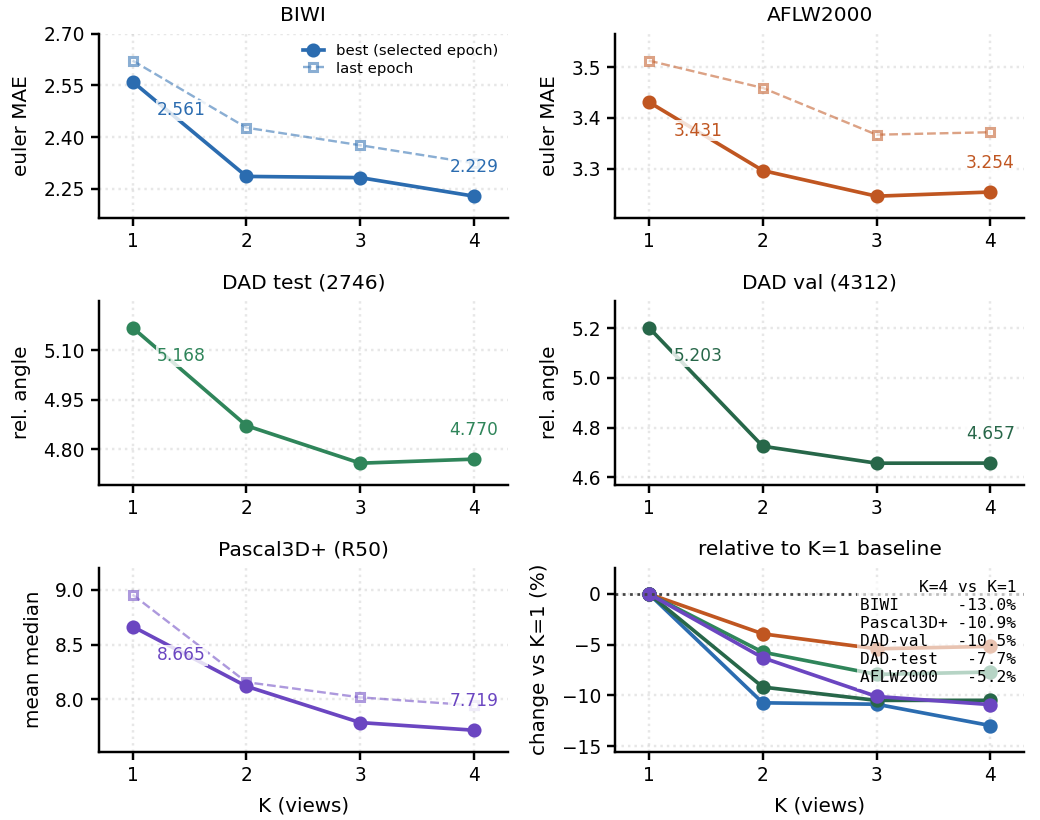}
	\vspace{-15pt}
	\caption{\textbf{Scaling behavior of $K$.} We present absolute or relative rotation error as the number of training branches $K$ increases across BIWI, AFLW2000, and DAD-3DHeads (DINOv3-S backbone), as well as Pascal3D+ (ResNet-50 backbone).}
	\label{fig:scaling}
	\vspace{-15pt}
\end{figure}

\begin{table}[t]\scriptsize 
	\centering
	\caption{Ablation studies on manifold weighting schemes, averaging operators, and tripartite loss components on \textbf{BIWI} (MAE) and \textbf{DAD-3DHeads} (Test Geodesic Error). Backbone is DINOv3-S.}
	\vspace{-5pt}
	\label{tab:ablation}
	\setlength{\tabcolsep}{2pt}
	\begin{tabular}{l|ccc}
	\Xhline{1.2pt}
	\textbf{Variant / Configuration} & \textbf{BIWI} & \textbf{\makecell{DAD-\\Test}} & \textbf{\makecell{Step \\Time}} \\
	\Xhline{1.2pt}
	\textit{Aggregation Weighting:} & & & \\
		\quad Learnable Attention Weighting $w_k(\mathbf{x})$ & 2.516 & 5.103 & 26.4 ms \\
	\hline
	\textit{Manifold Averaging Operator:} & & & \\
		\quad 6D Euclidean Mean + Gram-Schmidt & 2.494 & 4.951 & 15.6 ms \\
		\quad Quaternion Eigen-Averaging \cite{markley2007averaging} & 2.402 & 4.879 & 18.3 ms \\
		\quad Iterative Geodesic Fr\'echet Mean \cite{lou2020differentiating} & 2.315 & 4.815 & 42.4 ms \\
	\hline
	\textit{Tripartite Objective \& Symmetry:} & & & \\
		\quad w/o Compactness Distillation $\mathcal{L}_{\text{compact}}$ ($\lambda_1 = 0$) & 2.427 & 4.893 & 14.0 ms \\
		\quad w/o Branch Equivariant Anchor $\mathcal{L}_{\text{equiv}}$ ($\lambda_2 = 0$) & 2.366 & 4.850 & 13.2 ms \\
		\quad w/o $\mathbb{Z}_2$-Mirror Conjugation ($M_x R_k M_x$) & 2.328 & 4.806 & 14.6 ms \\
	\hline
	\textbf{MaGA (Full Model, Chordal SVD + Uniform)} & \textbf{2.289} & \textbf{4.770} & 16.8 ms \\
	\Xhline{1.2pt}
	\end{tabular}
	\vspace{-10pt}
\end{table}

\subsection{Ablation Studies on Compute-Matched Controls and Convergence Dynamics}

A critical question for multi-branch training frameworks is whether performance gains stem from genuine geometric regularization or merely from exposing the network to $K\times$ more augmented image views and gradient updates. To isolate this factor, Table~\ref{tab:compute_control} evaluates two strict compute-matched single-branch baselines on BIWI and DAD-3DHeads: \textbf{(i)} Baseline ($K\times$ Epochs), which matches total forward–backward passes ($4\times$ training epochs), and \textbf{(ii)} Baseline ($K\times$ Batch Size), which matches per-step sample throughput ($4\times$ mini-batch size). Neither compute-matched baseline improves meaningfully over the standard $1\times$ baseline—exhibiting early saturation and mild overfitting—whereas MaGA achieves substantial error reductions under the exact same computational budget.

Figure~\ref{fig:scaling} further illustrates the scaling behavior across $K \in \{1, 2, 3, 4\}$. Increasing $K$ yields monotonic error reductions that saturate around $K=4$, with steeper improvements on high-variance full-$\mathcal{SO}(3)$ benchmarks than on constrained near-frontal datasets. Tracking intra-sample angular dispersion across augmented views during training confirms Proposition~\ref{propA}: MaGA actively suppresses tangent-space prediction variance around the chordal barycenter, accelerating convergence while keeping test-time latency unchanged. 

\subsection{Ablation Studies on Manifold Operators and Tripartite Components}
To validate our theoretical design choices, Table~\ref{tab:ablation} dissects MaGA along three axes on BIWI and DAD-3DHeads:

\textbf{Uniform vs. Learnable Attention Weighting (Validating Proposition~\ref{propA}):}
Introducing a learnable attention head to predict branch weights $w_k(\mathbf{x})$ underperforms uniform weighting ($w_k = 1/K$) and regresses toward the $K=1$ baseline. Consistent with Proposition~\ref{propA}, asymmetric weighting breaks symmetry across i.i.d. perturbations and triggers branch weight collapse onto the easiest unoccluded view, forfeiting variance reduction.

\textbf{Manifold Averaging Operators (Validating Proposition~\ref{propB}):}
Replacing closed-form chordal SVD projection with 6D Euclidean averaging followed by Gram-Schmidt orthogonalization noticeably degrades accuracy, confirming the primary-axis bias analyzed in Proposition~\ref{propB}. Quaternion eigenvalue averaging \cite{markley2007averaging} performs slightly worse due to antipodal sign handling, while iterative geodesic Fréchet averaging \cite{lou2020differentiating} achieves comparable accuracy at substantially higher per-step backpropagation cost. Chordal $L_2$ SVD averaging offers the best accuracy–efficiency trade-off.

\textbf{Tripartite Loss Components and $\mathbb{Z}_2$ Equivariance:}
Removing $\mathcal{L}_{\text{compact}}$ causes the largest single-pass ($K=1$) accuracy drop, confirming its essential role in distilling multi-branch barycentric consensus into the backbone. Removing $\mathcal{L}_{\text{equiv}}$ destabilizes early optimization via collective barycenter drift, while omitting $\mathbb{Z}_2$-mirror conjugation ($M_x R_k M_x$) forfeits reflection-equivariant supervision.

\begin{table}[t]\scriptsize 
	\centering
	\caption{Cross-backbone generalization on \textbf{BIWI} / \textbf{AFLW2000} and angular-regime breakdown on \textbf{DAD-3DHeads} Test Set.}
	\vspace{-5pt}
	\label{tab:backbone_regime}
	\setlength{\tabcolsep}{1.5pt}
	\begin{tabular}{l|cc|cccc}
	\Xhline{1.2pt}
	\multirow{3}{*}{\textbf{Backbone / Method}} & \textbf{BIWI} & \textbf{AFLW2000} & \multicolumn{4}{c}{\textbf{DAD-Test by Angle ($^\circ$ $\downarrow$)}} \\
	 & \makecell{Avg \\MAE} &  \makecell{Avg \\MAE} & \makecell{ $[0,45)$ \\ 66.9\% } & \makecell{ $[45,90)$ \\ 27.6\% } & \makecell{ $[90,180]$ \\ 5.5\% } & \makecell{ Overall \\ 100\%} \\
	\Xhline{1.2pt}
	RepVGG-B1g2 & 2.692 & 3.443 & 3.597 & 6.621 & 22.371 & 5.466 \\
	\quad \textbf{+ MaGA (Ours)} & 2.367 & 3.344 & 3.654 & 6.240 & 16.324 & 5.066 \\
	\hline
	EfficientNetV2-S & 2.872 & 3.346 & 3.634 & 6.328 & 19.375 & 5.155 \\
	\quad \textbf{+ MaGA (Ours)} & 2.344 & 3.246 & 3.337 & 5.858 & 17.312 & 4.871 \\
	\hline
	DINOv3-Small & 2.561 & 3.431 & 3.599 & 6.358 & 18.547 & 5.168 \\
	\quad \textbf{+ MaGA (Ours)} & 2.293 & 3.254 & 3.398 & 5.764 & 16.462 & 4.770 \\
	\hline
	DINOv3-Base & 2.397 & 3.408 & 3.545 & 6.226 & 18.446 & 5.106 \\
	\quad \textbf{+ MaGA (Ours)} & 2.235 & 3.118 & 3.365 & 5.676 & 14.630 & 4.556 \\
	\Xhline{1.2pt}
	\end{tabular}
	\vspace{-5pt}
\end{table}

\begin{figure}[t]
	\centering
	\includegraphics[width=\linewidth]{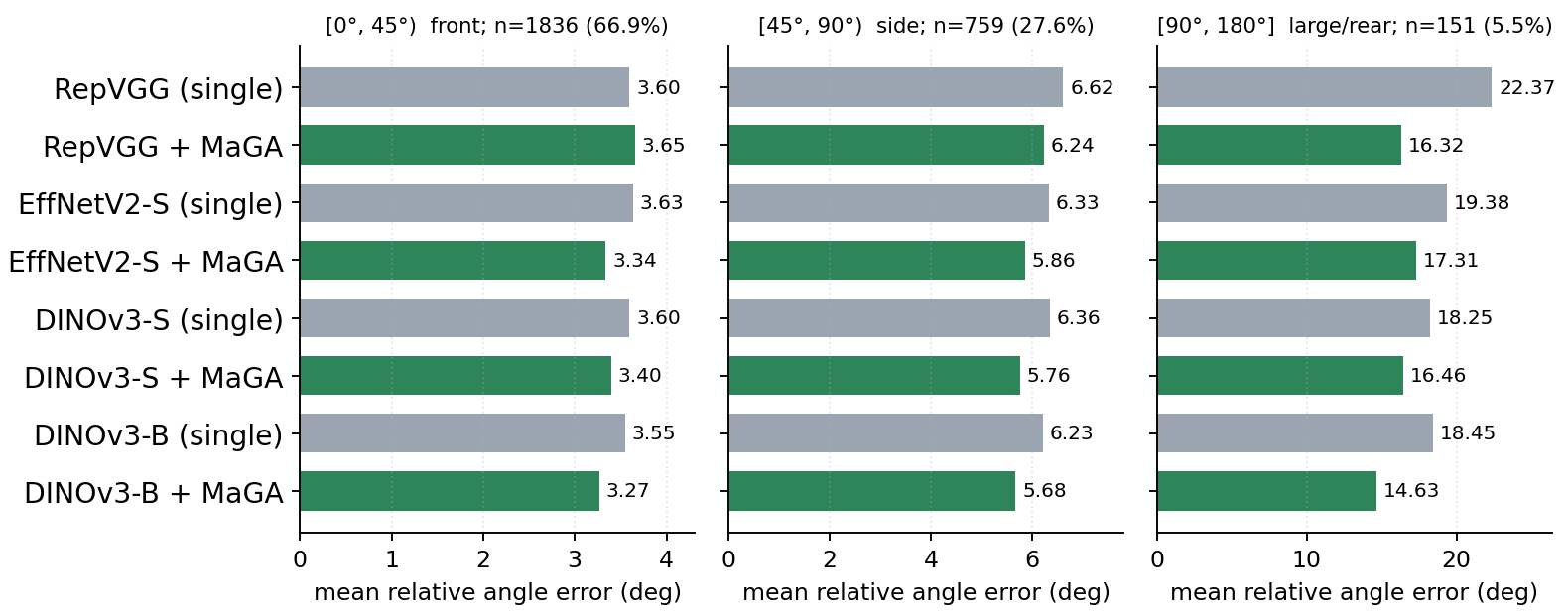}
	\vspace{-10pt}
	\caption{\textbf{Detailed stratified error analysis on DAD-3DHeads.} The basis for binning is the geodesic angle of the rotation matrix relative to the frontal orientation (the identity matrix).}
	\label{fig:dad_buckets}
	\vspace{-10pt}
\end{figure}

\begin{figure}[t]
	\centering
	\includegraphics[width=\columnwidth]{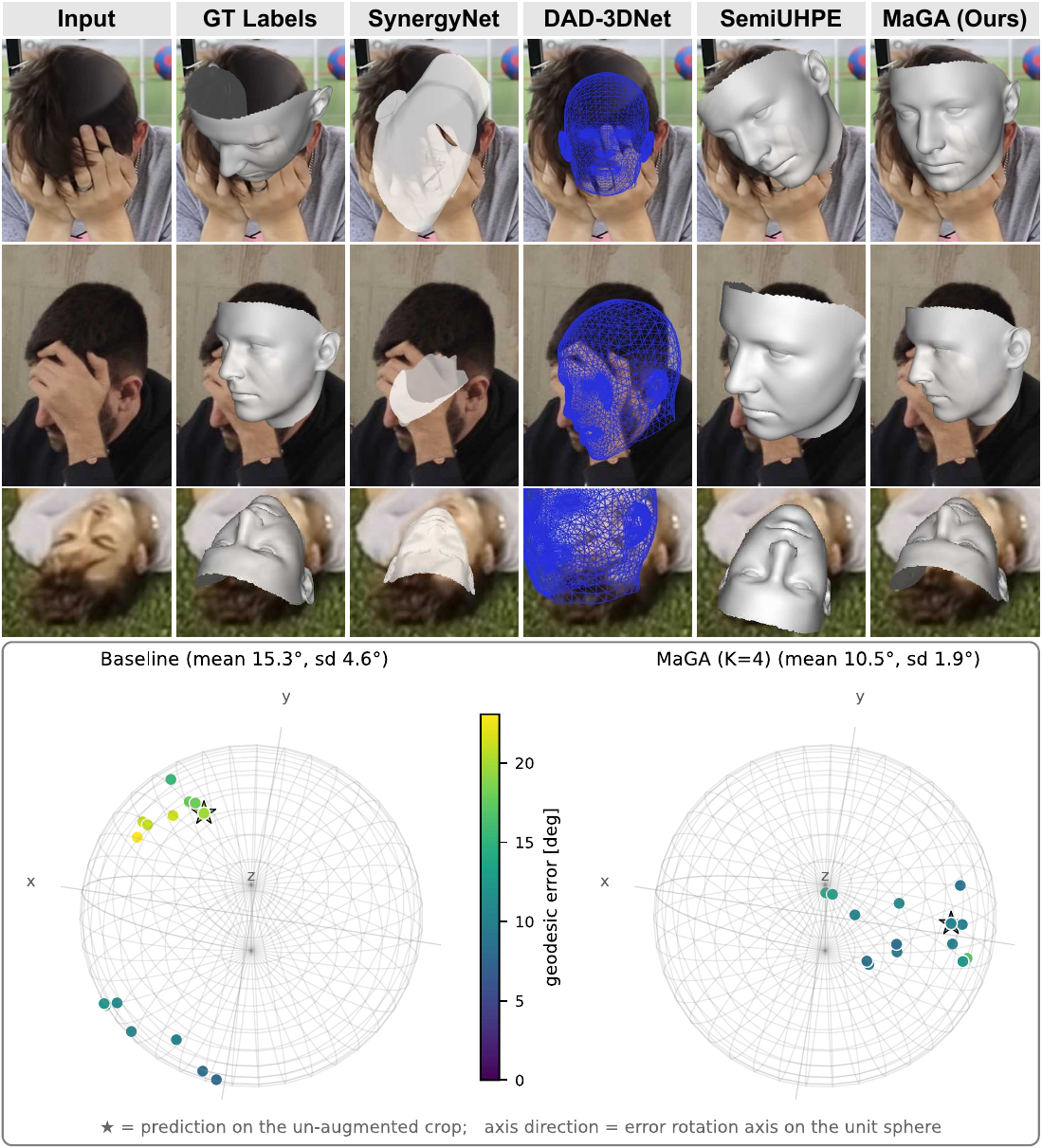}
	\vspace{-15pt}
	\caption{\textbf{Qualitative comparisons and manifold dispersion analysis.} The used backbone of baseline or MaGA is DINOv3-B. \textbf{(Top)} Prediction results of single-pass MaGA on challenging samples from DAD-3DHeads test-set, where the other compared methods fail. Please note that the rendered human faces included are used solely to provide a more intuitive illustration of 3D orientation following SemiUHPE~\cite{zhou2025semi}. \textbf{(Bottom)} Prediction distribution on $\mathcal{SO}(3)$ across 30 stochastic augmentations of a single occluded test sample: whereas the baseline scatters widely in the tangent space, MaGA forms a tight cluster around the ground truth, visually confirming Proposition~\ref{propA}.}
	\label{fig:qualitative}
	\vspace{-12pt}
\end{figure}

\subsection{Full-$\mathcal{SO}(3)$ Range Estimation Robustness and Backbone Generalization}

Finally, Table~\ref{tab:backbone_regime} evaluates MaGA's architectural generality and angular-regime robustness. Across convolutional and vision-transformer backbones—including RepVGG, EfficientNetV2, and DINOv3—MaGA delivers consistent gains over single-branch baselines without modifying backbone layers. Furthermore, stratifying test samples on DAD-3DHeads into near-frontal/small-angle ($[0^\circ, 45^\circ)$), moderate ($[45^\circ, 90^\circ)$), and extreme/full-range ($[90^\circ, 180^\circ]$) regimes reveals that MaGA's relative error reduction is most pronounced in the $[90^\circ, 180^\circ]$ regime (see Figure~\ref{fig:dad_buckets} for a detailed bucketed breakdown on DAD-3DHeads test-set), confirming strong robustness far from the identity rotation. Visually, Figure~\ref{fig:qualitative} further corroborates these advantages, demonstrating that MaGA accurately recovers 3D orientations under heavy occlusion, extreme viewpoints, and symmetric ambiguity while concentrating perturbed predictions into a tight cluster around the ground truth on $\mathcal{SO}(3)$.

\section{Conclusion and Limitations}
We introduced MaGA (Manifold Geometry Averaging), a plug-and-play training framework for robust $\mathcal{SO}(3)$ rotation estimation built upon continuous 6D representations. By combining closed-form chordal $L_2$ averaging via SVD, inter-branch compactness alignment, and $\mathbb{Z}_2$-mirror reflection equivariant augmentations, MaGA suppresses tangent-space prediction noise during training and distills multi-view geometric consensus into a standard single-pass network. Extensive experiments across four benchmarks—spanning constrained and unconstrained 3D head pose estimation as well as category-agnostic 3D object rotation estimation—demonstrate that MaGA consistently surpasses specialized probabilistic and equivariant baselines while adding zero parameters or latency at inference time. Compute-matched controls and operator ablations further verify that these improvements arise from isotropic geometric variance reduction rather than increased training exposure.

\textbf{Limitations and Future Work.} While MaGA incurs no overhead at test time, propagating $K$ augmented views proportionally increases training compute and memory footprint, though $K=4$ already achieves near-saturated accuracy across all tested benchmarks. Furthermore, the current framework focuses exclusively on pure orientation regression on $\mathcal{SO}(3)$ and restricts equivariant augmentations to discrete horizontal reflections to avoid image interpolation artifacts. Extending closed-form manifold averaging to the coupled $\mathbf{SE}(3)$ group for joint 6-DoF object pose estimation and high-DoF visuomotor robotic manipulation is a natural direction for future investigation.

\newpage







\section*{AI Use Statement}


During the preparation of this manuscript, large language models (LLMs) were used solely as writing and editorial assistants—specifically to help structure the narrative, refine academic English phrasing, format LaTeX tables, and check the clarity of mathematical exposition. All core research ideas, algorithmic designs, theoretical derivations, experimental implementations, and empirical evaluations were conceived, executed, and verified entirely by the authors. The authors have thoroughly reviewed and edited all AI-assisted content and take full responsibility for the accuracy, originality, and integrity of the entire paper.

\section*{Impact Statement}




This paper presents foundational methodological research aimed at improving the geometric robustness and training efficiency of 3D rotation estimation models on $\mathcal{SO}(3)$. Potential downstream applications include augmented reality, human–computer interaction, and robotic perception. We do not foresee direct negative societal consequences arising from this work beyond those inherent to general computer vision and real-world robotic systems.

\nocite{langley00}

\bibliography{refs}
\bibliographystyle{style/icml2027}

\newpage
\appendix
\onecolumn

\newcommand{\apptocsec}[2]{%
  \noindent\textbf{Appendix \ref{#1}. \hyperref[#1]{#2}} \dotfill \pageref{#1}\par\vspace{2pt}%
}
\newcommand{\apptocsub}[2]{%
  \noindent\hspace*{1.5em}\ref{#1}\ \hyperref[#1]{#2} \dotfill \pageref{#1}\par\vspace{1.5pt}%
}

\begin{center}
\begin{minipage}{0.96\textwidth}
	\hrule height 1.0pt
	\vspace{6pt}
	\textbf{\normalsize Appendix Contents}
	\vspace{4pt}
	\hrule height 0.5pt
	\vspace{6pt}
	
	\apptocsec{app:proofs}{Proofs of Theoretical Propositions}
	\apptocsub{app:z2_proof}{Group-Theoretic Verification of $\mathbb{Z}_2$-Mirror Conjugation}
	\apptocsub{app:prop1_proof}{Proof of Proposition 3.1 (Tangent-Space Variance Reduction and Uniform Weight Optimality)}
	\apptocsub{app:prop2_proof}{Proof of Proposition 3.2 (Isotropic Orthogonal Projection vs.\ Gram-Schmidt Bias)}
	\vspace{3pt}
	
	\apptocsec{app:svd}{Differentiable SVD Projection: Gradient Derivation, Stability, and Algorithm}
	\apptocsub{app:svd_grad}{Analytical Backpropagation Through Closed-Form SVD Projection}
	\apptocsub{app:svd_stability}{Singular-Value Degeneracy and Spectral-Gap Clamping Analysis}
	\apptocsub{app:svd_algo}{End-to-End Training Algorithm and PyTorch Implementation}
	\vspace{3pt}
	
	\apptocsec{app:details}{Extended Implementation Details and Benchmark Protocols}
	\apptocsub{app:impl_env}{Hardware, Software, and Training Configuration}
	\apptocsub{app:impl_aug}{Stochastic Augmentation Pipeline and Exact Hyperparameters}
	\apptocsub{app:impl_datasets}{Dataset Preprocessing, Bounding-Box Cropping, and Evaluation Metrics}
	\apptocsub{app:impl_compute}{Computational Complexity, Training Throughput, and Zero-Overhead Inference}
	\vspace{3pt}
	
	\apptocsec{app:hyperparams}{Hyperparameter Sensitivity and Training Dynamics Analysis}
	\apptocsub{app:hyper_weights}{Sensitivity to Tripartite Loss Weights $(\lambda_1, \lambda_2)$}
	\apptocsub{app:hyper_k}{View Multiplicity Scaling ($K$) and Selection-Free Evaluation}
	\apptocsub{app:hyper_dynamics}{Multi-Seed Statistical Stability and Branch Weight Collapse Mechanism}
	\vspace{3pt}
	
	\apptocsec{app:extended}{Extended Per-Category Results, Qualitative Visualizations, and Failure Cases}
	\apptocsub{app:ext_pascal}{Extended Protocol Evaluation and Per-Category Breakdown on Pascal3D+}
	\apptocsub{app:ext_qual}{Cross-Benchmark Qualitative Visualizations (AFLW2000, DAD-3DHeads, and Pascal3D+)}
	\apptocsub{app:ext_disp}{Additional Spherical Tangent-Space Dispersion Visualizations}
	\apptocsub{app:ext_failure}{Failure Case Analysis and Physical Ambiguity Boundaries}
	
	\vspace{4pt}
	\hrule height 1.0pt
	\end{minipage}
\end{center}
\vspace{10pt}


\section{Proofs of Theoretical Propositions}\label{app:proofs}

In this appendix, we provide detailed mathematical derivations supporting the theoretical claims in Section~\ref{method}. Specifically, Section~\ref{app:z2_proof} verifies the group-equivariant conjugation law under $\mathbb{Z}_2$-mirror reflections, Section~\ref{app:prop1_proof} presents the complete proof of Proposition~\ref{propA} on tangent-space variance reduction and uniform weight optimality, and Section~\ref{app:prop2_proof} proves Proposition~\ref{propB}  regarding the isotropic projection property of chordal SVD averaging versus Gram-Schmidt orthogonalization.

\subsection{Group-Theoretic Verification of $\mathbb{Z}_2$-Mirror Conjugation}
\label{app:z2_proof}

Consider a standard right-handed camera coordinate frame where the $X$-axis points right, the $Y$-axis points down, and the $Z$-axis points forward along the optical axis. Let $\mathbf{p} = [x, y, z]^\top \in \mathbb{R}^3$ denote a 3D point on the target object or head in the local canonical coordinate frame, and let $R_{\mathrm{gt}} \in \mathcal{SO}(3)$ map local object coordinates to camera coordinates via $\mathbf{p}_{\mathrm{cam}} = R_{\mathrm{gt}} \mathbf{p}$ (up to translation).

Under perspective projection $(u, v) = (f_x x_{\mathrm{cam}} / z_{\mathrm{cam}}, f_y y_{\mathrm{cam}} / z_{\mathrm{cam}})$, applying a horizontal image reflection $\sigma_x: (u, v) \mapsto (-u, v)$ corresponds in 3D camera space to a planar reflection across the $YZ$-plane represented by the diagonal reflection matrix
\begin{equation}
	M_x = \mathrm{diag}(-1, 1, 1) \in \mathrm{O}(3) \setminus \mathcal{SO}(3),
\end{equation}
which satisfies $M_x^\top = M_x$, $M_x^2 = I_3$, and $\det(M_x) = -1$. Reflecting the camera-space point yields $\mathbf{p}_{\mathrm{cam}}^{\mathrm{flip}} = M_x \mathbf{p}_{\mathrm{cam}} = M_x R_{\mathrm{gt}} \mathbf{p}$. However, because $\det(M_x R_{\mathrm{gt}}) = -1$, the matrix $M_x R_{\mathrm{gt}}$ is an improper rotation (orientation-reversing) and does not belong to $\mathcal{SO}(3)$. To maintain a right-handed local object coordinate system under horizontal reflection, the local basis itself undergoes the matching reflection $\mathbf{p}^{\mathrm{flip}} = M_x \mathbf{p}$, leading to
\begin{equation}
	\mathbf{p}_{\mathrm{cam}}^{\mathrm{flip}} = M_x R_{\mathrm{gt}} M_x \mathbf{p}^{\mathrm{flip}} = R_{\mathrm{flip}} \mathbf{p}^{\mathrm{flip}}, \qquad R_{\mathrm{flip}} \triangleq M_x R_{\mathrm{gt}} M_x.
\end{equation}
We verify that $R_{\mathrm{flip}}$ belongs strictly to the special orthogonal group $\mathcal{SO}(3)$:
\begin{align}
	R_{\mathrm{flip}}^\top R_{\mathrm{flip}} &= (M_x R_{\mathrm{gt}} M_x)^\top (M_x R_{\mathrm{gt}} M_x) = M_x^\top R_{\mathrm{gt}}^\top (M_x^\top M_x) R_{\mathrm{gt}} M_x = M_x^\top (R_{\mathrm{gt}}^\top R_{\mathrm{gt}}) M_x = M_x^\top M_x = I_3, \\
	\det(R_{\mathrm{flip}}) &= \det(M_x)\det(R_{\mathrm{gt}})\det(M_x) = (-1)(+1)(-1) = +1.
\end{align}
Explicitly writing $R_{\mathrm{gt}} = [r_{ij}]_{i,j=1}^3$, the conjugated matrix takes the form
\begin{equation}
	R_{\mathrm{flip}} = M_x R_{\mathrm{gt}} M_x =
	\begin{bmatrix}
	r_{11} & -r_{12} & -r_{13} \\
	-r_{21} & r_{22} & r_{23} \\
	-r_{31} & r_{32} & r_{33}
	\end{bmatrix},
\end{equation}
which geometrically negates the yaw and roll angles while preserving the pitch angle. Because $M_x$ is an involution ($M_x^{-1} = M_x$), any raw network prediction $R_k \in \mathcal{SO}(3)$ produced on a horizontally reflected view $\mathcal{T}_{\mathrm{flip}}^{(k)} = \sigma_x$ is mapped back to the canonical orientation frame via the inverse group conjugation $\tilde{R}_k = M_x R_k M_x$, ensuring that all $K$ canonical predictions $\{\tilde{R}_k\}_{k=1}^K$ estimate the common target $R_{\mathrm{gt}}$.

\subsection{Proof of Proposition~\ref{propA} (Tangent-Space Variance Reduction and Uniform Weight Optimality)}
\label{app:prop1_proof}

\begin{proof}
Recall that for any simplex weight vector $\mathbf{w} = (w_1, \dots, w_K) \in \Delta^{K-1}$ satisfying $\sum_{k=1}^K w_k = 1$ and $w_k \ge 0$, the weighted chordal $L_2$ barycenter $\bar{R}(\mathbf{w}) \in \mathcal{SO}(3)$ is defined as the global minimizer of the weighted sum of squared chordal distances:
\begin{equation}
	\bar{R}(\mathbf{w}) = \arg\min_{R \in \mathcal{SO}(3)} \sum_{k=1}^{K} w_k \|\tilde{R}_k - R\|_F^2 = \arg\max_{R \in \mathcal{SO}(3)} \mathrm{tr}\!\left(R^\top M(\mathbf{w})\right), \qquad M(\mathbf{w}) \triangleq \sum_{k=1}^{K} w_k \tilde{R}_k.
	\label{eq:app_weighted_procrustes}
\end{equation}

\textbf{Step 1: First-order optimality condition on $\mathcal{SO}(3)$.}
Consider an arbitrary infinitesimal tangent perturbation of $\bar{R}(\mathbf{w})$ parameterized as $R(\boldsymbol{\delta}) = \bar{R}(\mathbf{w}) \exp([\boldsymbol{\delta}]_\times)$, where $\boldsymbol{\delta} \in \mathbb{R}^3$ and $[\cdot]_\times : \mathbb{R}^3 \to \mathfrak{so}(3)$ is the skew-symmetric cross-product operator. Expanding $\exp([\boldsymbol{\delta}]_\times) = I_3 + [\boldsymbol{\delta}]_\times + \mathcal{O}(\|\boldsymbol{\delta}\|_2^2)$, the objective in Eq.~\eqref{eq:app_weighted_procrustes} becomes
\begin{equation}
	\mathrm{tr}\!\left(R(\boldsymbol{\delta})^\top M(\mathbf{w})\right) = \mathrm{tr}\!\left(\bar{R}(\mathbf{w})^\top M(\mathbf{w})\right) + \mathrm{tr}\!\left([\boldsymbol{\delta}]_\times^\top \bar{R}(\mathbf{w})^\top M(\mathbf{w})\right) + \mathcal{O}(\|\boldsymbol{\delta}\|_2^2).
\end{equation}
For $\bar{R}(\mathbf{w})$ to be stationary on $\mathcal{SO}(3)$, the linear directional derivative must vanish for all $\boldsymbol{\delta} \in \mathbb{R}^3$. Because $\mathrm{tr}([\boldsymbol{\delta}]_\times^\top A) = 0$ for all skew-symmetric $[\boldsymbol{\delta}]_\times \in \mathfrak{so}(3)$ if and only if $A$ is symmetric, the matrix $\bar{R}(\mathbf{w})^\top M(\mathbf{w})$ must have zero skew-symmetric part:
\begin{equation}
	\mathrm{skew}\!\left(\bar{R}(\mathbf{w})^\top M(\mathbf{w})\right) \triangleq \frac{1}{2}\left(\bar{R}(\mathbf{w})^\top M(\mathbf{w}) - M(\mathbf{w})^\top \bar{R}(\mathbf{w})\right) = \mathbf{0}_{3\times 3}.
	\label{eq:app_skew_opt}
\end{equation}

\textbf{Step 2: Lie-algebraic tangent expansion around $R_{\mathrm{gt}}$.}
Express each canonical branch prediction via $\tilde{R}_k = R_{\mathrm{gt}} \exp([\boldsymbol{\eta}_k]_\times)$ and parameterize the weighted barycenter as $\bar{R}(\mathbf{w}) = R_{\mathrm{gt}} \exp([\bar{\boldsymbol{\eta}}(\mathbf{w})]_\times)$, where $\bar{\boldsymbol{\eta}}(\mathbf{w}) = \log(R_{\mathrm{gt}}^\top \bar{R}(\mathbf{w}))^\vee \in \mathbb{R}^3$ denotes the barycentric error vector in the Lie algebra $\mathfrak{so}(3)$. Using the Taylor expansion of the matrix exponential around the identity,
\begin{equation}
	\exp([\boldsymbol{\eta}_k]_\times) = I_3 + [\boldsymbol{\eta}_k]_\times + \frac{1}{2}[\boldsymbol{\eta}_k]_\times^2 + \mathcal{O}(\|\boldsymbol{\eta}_k\|_2^3), \qquad
	\exp(-[\bar{\boldsymbol{\eta}}(\mathbf{w})]_\times) = I_3 - [\bar{\boldsymbol{\eta}}(\mathbf{w})]_\times + \frac{1}{2}[\bar{\boldsymbol{\eta}}(\mathbf{w})]_\times^2 + \mathcal{O}(\|\bar{\boldsymbol{\eta}}(\mathbf{w})\|_2^3),
\end{equation}
and noting that $R_{\mathrm{gt}}^\top R_{\mathrm{gt}} = I_3$, we expand the product $\bar{R}(\mathbf{w})^\top M(\mathbf{w})$ as
\begin{align}
	\bar{R}(\mathbf{w})^\top M(\mathbf{w})
	&= \exp\!\left(-[\bar{\boldsymbol{\eta}}(\mathbf{w})]_\times\right) \sum_{k=1}^{K} w_k \exp\!\left([\boldsymbol{\eta}_k]_\times\right) \nonumber \\
	&= I_3 + \left[\sum_{k=1}^{K} w_k \boldsymbol{\eta}_k - \bar{\boldsymbol{\eta}}(\mathbf{w})\right]_\times + \frac{1}{2}[\bar{\boldsymbol{\eta}}(\mathbf{w})]_\times^2 + \frac{1}{2}\sum_{k=1}^{K} w_k [\boldsymbol{\eta}_k]_\times^2 - [\bar{\boldsymbol{\eta}}(\mathbf{w})]_\times \left[\sum_{k=1}^{K} w_k \boldsymbol{\eta}_k\right]_\times + \mathcal{O}(\|\boldsymbol{\eta}\|_2^3),
	\label{eq:app_prod_expand}
\end{align}
where $\|\boldsymbol{\eta}\|_2 \triangleq \max_{1 \le k \le K} \|\boldsymbol{\eta}_k\|_2$. Observe that for any skew-symmetric matrix $A = -A^\top$, its square $A^2$ is symmetric since $(A^2)^\top = (A^\top)^2 = (-A)^2 = A^2$. Consequently, both $\frac{1}{2}[\bar{\boldsymbol{\eta}}(\mathbf{w})]_\times^2$ and $\frac{1}{2}\sum_{k=1}^K w_k [\boldsymbol{\eta}_k]_\times^2$ vanish under $\mathrm{skew}(\cdot)$. Substituting Eq.~\eqref{eq:app_prod_expand} into the optimality condition Eq.~\eqref{eq:app_skew_opt} first yields $\bar{\boldsymbol{\eta}}(\mathbf{w}) = \sum_{k=1}^K w_k \boldsymbol{\eta}_k + \mathcal{O}(\|\boldsymbol{\eta}\|_2^2)$. Substituting this back into the quadratic cross-term gives
\begin{equation}
	[\bar{\boldsymbol{\eta}}(\mathbf{w})]_\times \left[\sum_{k=1}^{K} w_k \boldsymbol{\eta}_k\right]_\times = \left[\sum_{k=1}^{K} w_k \boldsymbol{\eta}_k\right]_\times^2 + \mathcal{O}(\|\boldsymbol{\eta}\|_2^3),
\end{equation}
whose leading quadratic term is also symmetric and thus annihilated by $\mathrm{skew}(\cdot)$. Therefore, the barycentric tangent error satisfies the second-order-accurate expansion
\begin{equation}
	\bar{\boldsymbol{\eta}}(\mathbf{w}) = \sum_{k=1}^{K} w_k \boldsymbol{\eta}_k + \mathcal{O}(\|\boldsymbol{\eta}\|_2^3).
	\label{eq:app_eta_bar}
\end{equation}

\textbf{Step 3: Expected squared geodesic error and Cauchy--Schwarz optimality.}
Taking the squared Euclidean norm in $\mathfrak{so}(3)$ (which coincides with the squared Riemannian geodesic distance $\|\log(R_{\mathrm{gt}}^\top \bar{R}(\mathbf{w}))\|_2^2$) yields
\begin{equation}
	\left\|\log\!\left(R_{\mathrm{gt}}^\top \bar{R}(\mathbf{w})\right)\right\|_2^2 = \|\bar{\boldsymbol{\eta}}(\mathbf{w})\|_2^2 = \left\|\sum_{k=1}^{K} w_k \boldsymbol{\eta}_k\right\|_2^2 + \mathcal{O}(\|\boldsymbol{\eta}\|_2^4).
\end{equation}
Under independent and identically distributed (i.i.d.) unbiased augmentations, we have $\mathbb{E}[\boldsymbol{\eta}_k] = \mathbf{0}$ and $\mathbb{E}[\boldsymbol{\eta}_k^\top \boldsymbol{\eta}_l] = \delta_{kl}\,\mathrm{tr}(\Sigma_\eta)$ for all $k, l \in \{1, \dots, K\}$, where $\delta_{kl}$ is the Kronecker delta. Taking expectations on both sides gives
\begin{equation}
	\mathbb{E}\!\left[\left\|\log\!\left(R_{\mathrm{gt}}^\top \bar{R}(\mathbf{w})\right)\right\|_2^2\right]
	= \sum_{k=1}^{K} \sum_{l=1}^{K} w_k w_l \, \mathbb{E}[\boldsymbol{\eta}_k^\top \boldsymbol{\eta}_l] + \mathcal{O}\!\left(\mathbb{E}[\|\boldsymbol{\eta}\|_2^3]\right)
	= \left(\sum_{k=1}^{K} w_k^2\right)\mathrm{tr}(\Sigma_\eta) + \mathcal{O}\!\left(\mathbb{E}[\|\boldsymbol{\eta}\|_2^3]\right).
	\label{eq:app_expected_var}
\end{equation}
Finally, to minimize the leading variance coefficient $\sum_{k=1}^K w_k^2$ over the probability simplex $\Delta^{K-1} = \{\mathbf{w} \in \mathbb{R}^K \mid \sum_{k=1}^K w_k = 1, \, w_k \ge 0\}$, we apply the Cauchy--Schwarz inequality:
\begin{equation}
	1 = \left(\sum_{k=1}^{K} 1 \cdot w_k\right)^2 \le \left(\sum_{k=1}^{K} 1^2\right)\left(\sum_{k=1}^{K} w_k^2\right) = K \sum_{k=1}^{K} w_k^2 \implies \sum_{k=1}^{K} w_k^2 \ge \frac{1}{K},
\end{equation}
with equality holding if and only if $w_1 = w_2 = \dots = w_K = 1/K$. Conversely, if learnable attention weights collapse onto a single dominant branch ($w_{k^*} \to 1$ and $w_{k \neq k^*} \to 0$), then $\sum_{k=1}^K w_k^2 \to 1$, forfeiting the $1/K$ variance reduction factor. This completes the proof.
\end{proof}

\subsection{Proof of Proposition~\ref{propB} (Isotropic Orthogonal Projection vs. Gram-Schmidt Bias)}
\label{app:prop2_proof}

\begin{proof}
We compare the geometric and algebraic sensitivity of the two aggregation operators when reconciling non-orthogonal intermediate representations onto $\mathcal{SO}(3)$.

\textbf{Part 1: Asymmetric primary-axis bias in 6D Euclidean averaging + Gram-Schmidt.}
Let $\mathbf{v}_k = [\mathbf{a}_k; \mathbf{b}_k] \in \mathbb{R}^6$ denote the raw 6D network outputs across branches $k = 1, \dots, K$, and let $\bar{\mathbf{v}} = \frac{1}{K}\sum_{k=1}^K \mathbf{v}_k = [\bar{\mathbf{a}}; \bar{\mathbf{b}}]$ be their Euclidean mean in $\mathbb{R}^6$. Applying Gram-Schmidt orthogonalization $\Pi_{\mathcal{SO}(3)}(\bar{\mathbf{v}}) = [\mathbf{e}_1^{\mathrm{GS}}, \mathbf{e}_2^{\mathrm{GS}}, \mathbf{e}_3^{\mathrm{GS}}]$ produces
\begin{equation}
	\mathbf{e}_1^{\mathrm{GS}} = \frac{\bar{\mathbf{a}}}{\|\bar{\mathbf{a}}\|_2}, \qquad
	\mathbf{e}_2^{\mathrm{GS}} = \frac{(I_3 - \mathbf{e}_1^{\mathrm{GS}}(\mathbf{e}_1^{\mathrm{GS}})^\top)\bar{\mathbf{b}}}{\|(I_3 - \mathbf{e}_1^{\mathrm{GS}}(\mathbf{e}_1^{\mathrm{GS}})^\top)\bar{\mathbf{b}}\|_2}, \qquad
	\mathbf{e}_3^{\mathrm{GS}} = \mathbf{e}_1^{\mathrm{GS}} \times \mathbf{e}_2^{\mathrm{GS}}.
\end{equation}
Inspecting the Jacobian of $\Pi_{\mathcal{SO}(3)}(\bar{\mathbf{v}})$ with respect to the two 3D sub-vectors reveals a fundamental structural asymmetry:
\begin{equation}
	\frac{\partial \mathbf{e}_1^{\mathrm{GS}}}{\partial \bar{\mathbf{a}}} = \frac{I_3 - \mathbf{e}_1^{\mathrm{GS}}(\mathbf{e}_1^{\mathrm{GS}})^\top}{\|\bar{\mathbf{a}}\|_2} \neq \mathbf{0}_{3\times 3}, \qquad
	\frac{\partial \mathbf{e}_1^{\mathrm{GS}}}{\partial \bar{\mathbf{b}}} = \mathbf{0}_{3\times 3}.
\end{equation}
Because $\frac{\partial \mathbf{e}_1^{\mathrm{GS}}}{\partial \bar{\mathbf{b}}} = \mathbf{0}_{3\times 3}$, the first orthonormal axis $\mathbf{e}_1^{\mathrm{GS}}$ is completely invariant to $\bar{\mathbf{b}}$ and receives zero angular correction during orthogonalization. Specifically, suppose the normalized mean axes $\hat{\mathbf{a}} = \bar{\mathbf{a}}/\|\bar{\mathbf{a}}\|_2$ and $\hat{\mathbf{b}} = \bar{\mathbf{b}}/\|\bar{\mathbf{b}}\|_2$ deviate from orthogonality by a small angle $\alpha$ such that $\hat{\mathbf{a}}^\top \hat{\mathbf{b}} = -\sin\alpha$ (i.e., $\angle(\hat{\mathbf{a}}, \hat{\mathbf{b}}) = \frac{\pi}{2} + \alpha$). Under Gram-Schmidt orthogonalization, the angular displacements between the input directions $(\hat{\mathbf{a}}, \hat{\mathbf{b}})$ and the projected orthonormal basis $(\mathbf{e}_1^{\mathrm{GS}}, \mathbf{e}_2^{\mathrm{GS}})$ are
\begin{equation}
	\angle(\mathbf{e}_1^{\mathrm{GS}}, \hat{\mathbf{a}}) = 0, \qquad \angle(\mathbf{e}_2^{\mathrm{GS}}, \hat{\mathbf{b}}) = |\alpha|,
\end{equation}
meaning 100\% of the non-orthogonality residual is absorbed by rotating the second axis $\hat{\mathbf{b}}$ within $\mathrm{span}(\hat{\mathbf{a}}, \hat{\mathbf{b}})$. Moreover, averaging unnormalized 6D vectors $\mathbf{v}_k$ in $\mathbb{R}^6$ implicitly weights each branch by its arbitrary feature magnitudes $\|\mathbf{a}_k\|_2$ and $\|\mathbf{b}_k\|_2$ prior to normalization.

\textbf{Part 2: Isotropic orthogonal projection via chordal $L_2$ SVD.}
In MaGA, each branch is first projected onto $\mathcal{SO}(3)$ so that every $\tilde{R}_k$ has unit-norm orthonormal columns, eliminating magnitude-induced weighting bias in $M = \frac{1}{K}\sum_{k=1}^K \tilde{R}_k$. Define the chordal SVD projection operator $\mathcal{P}_{\mathrm{SVD}}(M) \triangleq \arg\min_{R \in \mathcal{SO}(3)} \|R - M\|_F^2$. Because the Frobenius norm is unitarily invariant, for any left and right coordinate rotations $Q_L, Q_R \in \mathcal{SO}(3)$, we have
\begin{equation}
	\|R - Q_L M Q_R\|_F^2 = \|Q_L^\top R Q_R^\top - M\|_F^2,
\end{equation}
which immediately implies strict bi-equivariance:
\begin{equation}
	\mathcal{P}_{\mathrm{SVD}}(Q_L M Q_R) = Q_L \mathcal{P}_{\mathrm{SVD}}(M) Q_R, \qquad \forall Q_L, Q_R \in \mathcal{SO}(3).
	\label{eq:app_bi_equiv}
\end{equation}
In particular, choosing $Q_R$ to be any cyclic permutation of basis axes ($Q_R \in \mathcal{SO}(3)$ with $\det(Q_R)=+1$) proves that $\mathcal{P}_{\mathrm{SVD}}(\cdot)$ treats all three columns of $M$ identically, without privileging any primary axis.

To quantify the angular correction explicitly, consider a local orthonormal reference frame $R_0 = [\mathbf{r}_1, \mathbf{r}_2, \mathbf{r}_3] \in \mathcal{SO}(3)$ and write $M = R_0 (I_3 + E)$ for a small ambient perturbation $E \in \mathbb{R}^{3\times 3}$. Decomposing $E = S + [\boldsymbol{\omega}]_\times$ into its symmetric part $S = \frac{1}{2}(E + E^\top)$ and skew-symmetric part $[\boldsymbol{\omega}]_\times = \frac{1}{2}(E - E^\top)$, and parameterizing $R = R_0 \exp([\boldsymbol{\phi}]_\times)$, the chordal objective satisfies
\begin{align}
	\|R - M\|_F^2
	&= \left\|I_3 + [\boldsymbol{\phi}]_\times - \left(I_3 + S + [\boldsymbol{\omega}]_\times\right)\right\|_F^2 + \mathcal{O}(\|E\|_F^3) \nonumber \\
	&= \|S\|_F^2 + \|[\boldsymbol{\phi} - \boldsymbol{\omega}]_\times\|_F^2 - 2\,\mathrm{tr}\!\left(S^\top [\boldsymbol{\phi} - \boldsymbol{\omega}]_\times\right) + \mathcal{O}(\|E\|_F^3) \nonumber \\
	&= \|S\|_F^2 + 2\|\boldsymbol{\phi} - \boldsymbol{\omega}\|_2^2 + \mathcal{O}(\|E\|_F^3),
\end{align}
where $\mathrm{tr}(S^\top [\boldsymbol{\phi} - \boldsymbol{\omega}]_\times) = 0$ by orthogonality of symmetric and skew-symmetric subspaces. Thus, to first order, $\mathcal{P}_{\mathrm{SVD}}(M) = R_0 \exp([\boldsymbol{\omega}]_\times) + \mathcal{O}(\|E\|_F^2)$ projects out the symmetric strain $S$ orthogonally. Specifically, in the canonical example where two unit vectors $\hat{\mathbf{a}} = (\cos(\alpha/2), -\sin(\alpha/2), 0)^\top$ and $\hat{\mathbf{b}} = (-\sin(\alpha/2), \cos(\alpha/2), 0)^\top$ have angle $\frac{\pi}{2} + \alpha$, maximizing $\mathbf{e}_1^\top \hat{\mathbf{a}} + \mathbf{e}_2^\top \hat{\mathbf{b}}$ over orthonormal pairs $(\mathbf{e}_1, \mathbf{e}_2)$ yields $\mathbf{e}_1^{\mathrm{SVD}} = (1, 0, 0)^\top$ and $\mathbf{e}_2^{\mathrm{SVD}} = (0, 1, 0)^\top$, distributing the angular correction symmetrically across both axes:
\begin{equation}
	\angle(\mathbf{e}_1^{\mathrm{SVD}}, \hat{\mathbf{a}}) = \frac{|\alpha|}{2}, \qquad \angle(\mathbf{e}_2^{\mathrm{SVD}}, \hat{\mathbf{b}}) = \frac{|\alpha|}{2}.
\end{equation}
Hence, chordal SVD projection distributes orthogonalization corrections isotropically across the orthonormal frame and eliminates the primary-axis bias of Gram-Schmidt orthogonalization.
\end{proof}

\section{Differentiable SVD Projection: Gradient Derivation, Stability, and Algorithm}\label{app:svd}

In this appendix, we derive the exact analytical backward pass through the closed-form chordal $L_2$ Singular Value Decomposition (SVD) projection layer (Section~\ref{app:svd_grad}), analyze singular-value degeneracy and the spectral-gap clamping mechanism used to prevent gradient explosion (Section~\ref{app:svd_stability}), and provide both a formal training algorithm and a self-contained PyTorch implementation (Section~\ref{app:svd_algo}).

\subsection{Analytical Backpropagation Through Closed-Form SVD Projection}
\label{app:svd_grad}

Let $M = \frac{1}{K}\sum_{k=1}^{K} \tilde{R}_k \in \mathbb{R}^{3\times 3}$ denote the ambient Euclidean matrix mean of the $K$ canonical rotation predictions, and let $M = U \Sigma V^\top$ be its full SVD, where $U, V \in \mathrm{O}(3)$ are orthogonal matrices and $\Sigma = \mathrm{diag}(\sigma_1, \sigma_2, \sigma_3)$ contains the singular values ordered as $\sigma_1 \ge \sigma_2 \ge \sigma_3 \ge 0$. From Eq.~(6) in the main paper, the closed-form chordal $L_2$ barycenter on $\mathcal{SO}(3)$ is given by
\begin{equation}
	\bar{R} = U D V^\top, \qquad D \triangleq \mathrm{diag}(1, 1, d), \qquad d \triangleq \det(UV^\top) \in \{+1, -1\}.
	\label{eq:app_svd_fwd}
\end{equation}
Suppose a scalar training objective $\mathcal{L}$ (such as $\mathcal{L}_{\mathrm{MaGA}}$ in Eq.~(7)) depends on $\bar{R}$, and let $G \triangleq \nabla_{\bar{R}}\mathcal{L} \in \mathbb{R}^{3\times 3}$ denote the upstream Euclidean gradient with respect to $\bar{R}$. Our goal is to derive the closed-form backward gradient $\nabla_M \mathcal{L} \in \mathbb{R}^{3\times 3}$ satisfying the first-order differential identity $\mathrm{d}\mathcal{L} = \mathrm{tr}(G^\top \mathrm{d}\bar{R}) = \mathrm{tr}((\nabla_M \mathcal{L})^\top \mathrm{d}M)$.

\textbf{Step 1: Differential variations of the SVD factors.}
Assume locally distinct positive singular values ($\sigma_1 > \sigma_2 > \sigma_3 > 0$), so that $\det(M) \neq 0$ and the discrete sign $d = \det(UV^\top)$ is locally constant ($\mathrm{d}d = 0$). Taking the matrix differential of $M = U \Sigma V^\top$ yields
\begin{equation}
	\mathrm{d}M = \mathrm{d}U\,\Sigma V^\top + U\,\mathrm{d}\Sigma\,V^\top + U\Sigma\,\mathrm{d}V^\top.
\end{equation}
Multiplying on the left by $U^\top$ and on the right by $V$, and defining the transformed differential $\mathrm{d}\tilde{M} \triangleq U^\top \mathrm{d}M V$, we obtain
\begin{equation}
	\mathrm{d}\tilde{M} = \Omega_U \Sigma + \mathrm{d}\Sigma - \Sigma \Omega_V,
	\label{eq:app_dM_tilde}
\end{equation}
where $\Omega_U \triangleq U^\top \mathrm{d}U \in \mathfrak{so}(3)$ and $\Omega_V \triangleq V^\top \mathrm{d}V \in \mathfrak{so}(3)$ are skew-symmetric matrices ($\Omega_U^\top = -\Omega_U$, $\Omega_V^\top = -\Omega_V$) resulting from differentiating the orthogonality constraints $U^\top U = I_3$ and $V^\top V = I_3$. Because skew-symmetric matrices have zero diagonal entries ($(\Omega_U)_{ii} = (\Omega_V)_{ii} = 0$), equating the diagonal elements of Eq.~\eqref{eq:app_dM_tilde} gives $\mathrm{d}\sigma_i = (\mathrm{d}\tilde{M})_{ii}$. For each off-diagonal index pair $i \neq j$, Eq.~\eqref{eq:app_dM_tilde} yields the coupled $2\times 2$ linear system
\begin{equation}
	\begin{cases}
	(\mathrm{d}\tilde{M})_{ij} = (\Omega_U)_{ij}\sigma_j - \sigma_i(\Omega_V)_{ij}, \\[4pt]
	(\mathrm{d}\tilde{M})_{ji} = -(\Omega_U)_{ij}\sigma_i + \sigma_j(\Omega_V)_{ij}.
	\end{cases}
\end{equation}
Eliminating $(\Omega_V)_{ij}$ and $(\Omega_U)_{ij}$ respectively gives the explicit off-diagonal entries:
\begin{equation}
	(\Omega_U)_{ij} = F_{ij}\left(\sigma_j (\mathrm{d}\tilde{M})_{ij} + \sigma_i (\mathrm{d}\tilde{M})_{ji}\right), \qquad
	(\Omega_V)_{ij} = F_{ij}\left(\sigma_i (\mathrm{d}\tilde{M})_{ij} + \sigma_j (\mathrm{d}\tilde{M})_{ji}\right),
	\label{eq:app_omega_uv}
\end{equation}
where the inverse spectral-gap matrix $F \in \mathbb{R}^{3\times 3}$ is skew-symmetric ($F_{ji} = -F_{ij}$) with entries
\begin{equation}
	F_{ij} = \begin{cases}
	\dfrac{1}{\sigma_j^2 - \sigma_i^2}, & i \neq j, \\[8pt]
	0, & i = j.
	\end{cases}
	\label{eq:app_F_mat}
\end{equation}

\textbf{Step 2: Chain-rule pullback to $\nabla_M \mathcal{L}$.}
Differentiating $\bar{R} = U D V^\top$ with $\mathrm{d}D = \mathbf{0}_{3\times 3}$ gives
\begin{equation}
	\mathrm{d}\bar{R} = \mathrm{d}U\,D V^\top + U D\,\mathrm{d}V^\top = U\left(\Omega_U D - D \Omega_V\right)V^\top.
\end{equation}
Defining the rotated upstream gradient $\tilde{G} \triangleq U^\top G V$, the differential change in the scalar loss $\mathcal{L}$ expands as
\begin{align}
	\mathrm{d}\mathcal{L} = \mathrm{tr}\!\left(G^\top \mathrm{d}\bar{R}\right)
	&= \mathrm{tr}\!\left(\tilde{G}^\top \Omega_U D\right) - \mathrm{tr}\!\left(\tilde{G}^\top D \Omega_V\right) \nonumber \\
	&= \sum_{i,j=1}^{3} (\tilde{G} D)_{ij} (\Omega_U)_{ij} - \sum_{i,j=1}^{3} (D \tilde{G})_{ij} (\Omega_V)_{ij}.
\end{align}
Because $\Omega_U$ and $\Omega_V$ are skew-symmetric, only the skew-symmetric parts of their coefficients contribute to the inner product. Defining
\begin{equation}
	S_U \triangleq \mathrm{skew}(\tilde{G} D) = \frac{1}{2}\left(\tilde{G} D - D \tilde{G}^\top\right), \qquad
	S_V \triangleq -\mathrm{skew}(D \tilde{G}) = \frac{1}{2}\left(\tilde{G}^\top D - D \tilde{G}\right),
\end{equation}
we have $\mathrm{d}\mathcal{L} = \sum_{i,j} (S_U)_{ij} (\Omega_U)_{ij} + \sum_{i,j} (S_V)_{ij} (\Omega_V)_{ij}$. Substituting Eq.~\eqref{eq:app_omega_uv} and noting that the Hadamard products $H_U \triangleq F \odot S_U$ and $H_V \triangleq F \odot S_V$ are symmetric matrices (since both $F$ and $S_{U,V}$ are skew-symmetric), we obtain
\begin{align}
	\mathrm{d}\mathcal{L}
	&= \sum_{i,j=1}^{3} (H_U)_{ij} \left(\sigma_j (\mathrm{d}\tilde{M})_{ij} + \sigma_i (\mathrm{d}\tilde{M})_{ji}\right)
	 + \sum_{i,j=1}^{3} (H_V)_{ij} \left(\sigma_i (\mathrm{d}\tilde{M})_{ij} + \sigma_j (\mathrm{d}\tilde{M})_{ji}\right) \nonumber \\
	&= 2\sum_{i,j=1}^{3} \left(H_U \Sigma + \Sigma H_V\right)_{ij} (\mathrm{d}\tilde{M})_{ij}
	 = \mathrm{tr}\!\left(\left[2U\left((F \odot S_U)\Sigma + \Sigma(F \odot S_V)\right)V^\top\right]^\top \mathrm{d}M\right).
\end{align}
Consequently, the exact analytical backward gradient with respect to $M$ is
\begin{equation}
	\nabla_M \mathcal{L} = 2U\left((F \odot S_U)\Sigma + \Sigma(F \odot S_V)\right)V^\top,
	\label{eq:app_grad_M}
\end{equation}
which then propagates linearly to each canonical branch prediction via $\nabla_{\tilde{R}_k} \mathcal{L} = \frac{1}{K}\nabla_M \mathcal{L}$ for all $k = 1, \dots, K$.

\textbf{Remark (Cancellation near the manifold vs. off-manifold divergence).}
When $M$ lies arbitrarily close to $\mathcal{SO}(3)$ ($\Sigma \approx I_3$, $D = I_3$), we have $S_V \approx -S_U$, so the $(i,j)$ entry of $(F \odot S_U)\Sigma + \Sigma(F \odot S_V)$ simplifies via $(\sigma_j - \sigma_i)/(\sigma_j^2 - \sigma_i^2) = -(\sigma_i + \sigma_j)^{-1}$, which remains smoothly bounded even when $\sigma_i = \sigma_j = 1$. However, during training, $M = \frac{1}{K}\sum_{k=1}^K \tilde{R}_k$ is an ambient average of distinct rotations and generally departs from $\mathcal{SO}(3)$ ($S_V \neq -S_U$), preserving the inverse spectral gap $(\sigma_j^2 - \sigma_i^2)^{-1}$ in Eq.~\eqref{eq:app_grad_M}.

\subsection{Singular-Value Degeneracy and Spectral-Gap Clamping Analysis}
\label{app:svd_stability}

In early training iterations or under severe view ambiguity (e.g., symmetric objects or heavy occlusion where two branches predict nearly antipodal rotations separated by $\approx 180^\circ$), the ambient matrix mean $M$ can suffer two types of spectral degeneracy:
\begin{enumerate}
    \item \textbf{Antipodal cancellation ($\sigma_2 \approx \sigma_3 \approx 0$):} If two canonical predictions satisfy $\tilde{R}_1 \approx R$ and $\tilde{R}_2 \approx R\exp([\pi\mathbf{u}]_\times)$ for a unit axis $\mathbf{u}$, their average $M = \frac{1}{2}(\tilde{R}_1 + \tilde{R}_2) = R\,\mathbf{u}\mathbf{u}^\top$ has rank $1$ with singular values $(1, 0, 0)$, causing $|\sigma_2^2 - \sigma_3^2| \to 0$.
    \item \textbf{Isotropic dispersion ($\sigma_1 \approx \sigma_2 \approx \sigma_3 \approx c \in (0,1)$):} When $K \ge 3$ branches scatter isotropically around $R_{\mathrm{gt}}$, $M$ approaches a scaled identity matrix $c I_3$, driving all pairwise gaps $|\sigma_i^2 - \sigma_j^2| \to 0$ simultaneously.
\end{enumerate}
In both regimes, unregularized evaluation of $F_{ij} = (\sigma_j^2 - \sigma_i^2)^{-1}$ in Eq.~\eqref{eq:app_F_mat} produces unbounded gradients or \texttt{NaN}/\texttt{Inf} overflows in single-precision (\texttt{fp32}) arithmetic.

To guarantee smooth end-to-end optimization, we replace $F_{ij}$ in Eq.~\eqref{eq:app_grad_M} with the clamped inverse spectral-gap matrix $F^{(\epsilon)}$:
\begin{equation}
	F_{ij}^{(\epsilon)} = \begin{cases}
	\dfrac{\mathrm{sign}(\sigma_j^2 - \sigma_i^2)}{\max(|\sigma_j^2 - \sigma_i^2|, \epsilon)}, & i \neq j, \\[10pt]
	0, & i = j,
	\end{cases}
	\label{eq:app_clamped_F}
\end{equation}
where $\epsilon = 10^{-6}$ and we adopt the convention $\mathrm{sign}(0) = 0$ so that exact singular-value ties contribute zero spurious antisymmetric torque rather than numerical overflow.

\textbf{Lipschitz Gradient Bound.}
Because $U, V \in \mathrm{O}(3)$ are orthogonal, $\|S_U\|_F \le \|\tilde{G} D\|_F = \|G\|_F$ and $\|S_V\|_F \le \|G\|_F$. Moreover, by convexity of the spectral norm, $\sigma_1 = \|M\|_2 \le \frac{1}{K}\sum_{k=1}^K \|\tilde{R}_k\|_2 = 1$. Applying the Cauchy--Schwarz and submultiplicative norm inequalities to Eq.~\eqref{eq:app_grad_M} under $F^{(\epsilon)}$ yields the global backward Lipschitz bound:
\begin{equation}
	\|\nabla_M \mathcal{L}\|_F
	\le 2\sigma_1 \left(\|F^{(\epsilon)} \odot S_U\|_F + \|F^{(\epsilon)} \odot S_V\|_F\right)
	\le \frac{2\sigma_1}{\epsilon}\left(\|S_U\|_F + \|S_V\|_F\right)
	\le \frac{4}{\epsilon}\|\nabla_{\bar{R}}\mathcal{L}\|_F.
\end{equation}
Empirically, we found $\epsilon = 10^{-6}$ to provide an optimal balance between numerical safety and gradient fidelity: larger thresholds (e.g., $\epsilon = 10^{-3}$) attenuate legitimate rotational gradients when $\sigma_2$ and $\sigma_3$ are moderately close early in training, whereas significantly smaller thresholds (e.g., $\epsilon = 10^{-10}$) risk transient gradient spikes under \texttt{fp32} precision. With $\epsilon = 10^{-6}$, zero \texttt{NaN} events or gradient explosions occurred across all benchmarks, backbones, and random seeds.

\begin{algorithm}[t] 
	\caption{MaGA Training Step with Differentiable Chordal $L_2$ SVD Averaging}
	\label{alg:maga_train}
	\begin{algorithmic}[1]
	\REQUIRE Mini-batch $\{(I^{(b)}, R_{\mathrm{gt}}^{(b)})\}_{b=1}^{B}$, backbone $f_\theta$, view count $K$, loss weights $(\lambda_1, \lambda_2)$, clamping $\epsilon = 10^{-6}$.
	\FOR{$b = 1$ \textbf{to} $B$ \textbf{in parallel}}
	    \FOR{$k = 1$ \textbf{to} $K$ \textbf{in parallel}}
	        \STATE Sample $m_{b,k} \sim \mathrm{Bernoulli}(0.5)$ and set $\mathcal{T}_{\mathrm{flip}}^{(b,k)} \leftarrow \sigma_x$ if $m_{b,k}=1$ else $e$.
	        \STATE Sample photometric/spatial perturbation $\mathcal{T}_{\mathrm{app}}^{(b,k)}$ and generate $I_{b,k} = (\mathcal{T}_{\mathrm{app}}^{(b,k)} \circ \mathcal{T}_{\mathrm{flip}}^{(b,k)})(I^{(b)})$.
	    \ENDFOR
	\ENDFOR
	\STATE Reshape $\{I_{b,k}\}$ to $(B \cdot K) \times 3 \times H \times W$ and predict raw rotations $R_{b,k} = \Pi_{\mathcal{SO}(3)}(f_\theta(I_{b,k}))$.
	\STATE Align reflected branches to the canonical frame: $\tilde{R}_{b,k} \leftarrow M_x R_{b,k} M_x$ if $m_{b,k}=1$ else $R_{b,k}$.
	\STATE Compute ambient matrix mean $M^{(b)} = \frac{1}{K}\sum_{k=1}^{K} \tilde{R}_{b,k}$ for each sample $b \in \{1, \dots, B\}$.
	\STATE Project onto $\mathcal{SO}(3)$ via SVD $M^{(b)} = U^{(b)}\Sigma^{(b)}(V^{(b)})^\top$:
	\STATE \hspace{1em} $\bar{R}^{(b)} = U^{(b)}\,\mathrm{diag}\!\left(1, 1, \det(U^{(b)}(V^{(b)})^\top)\right)(V^{(b)})^\top$.
	\STATE Evaluate tripartite objective $\mathcal{L}_{\mathrm{MaGA}}$:
	\STATE \hspace{1em} $\mathcal{L}_{\mathrm{fusion}} = \frac{1}{B}\sum_{b=1}^{B} \|\bar{R}^{(b)} - R_{\mathrm{gt}}^{(b)}\|_F^2$, \quad
	$\mathcal{L}_{\mathrm{compact}} = \frac{1}{BK}\sum_{b=1}^{B}\sum_{k=1}^{K} \|\tilde{R}_{b,k} - \bar{R}^{(b)}\|_F^2$, \quad
	$\mathcal{L}_{\mathrm{equiv}} = \frac{1}{BK}\sum_{b=1}^{B}\sum_{k=1}^{K} \|\tilde{R}_{b,k} - R_{\mathrm{gt}}^{(b)}\|_F^2$.
	\STATE Compute $\nabla_M \mathcal{L}_{\mathrm{MaGA}}$ via Eq.~\eqref{eq:app_grad_M} with clamped spectral gaps $F^{(\epsilon)}$ (Eq.~\eqref{eq:app_clamped_F}) and update $\theta$.
	\end{algorithmic}
\end{algorithm}

\begin{figure}[]\footnotesize 
	\centering
	\begin{verbatim}
	import torch
	import torch.nn.functional as F

	class ChordalSVDAverage(torch.autograd.Function):
	    """Closed-form chordal L2 barycenter on SO(3) with spectral-gap clamping."""
	    @staticmethod
	    def forward(ctx, M: torch.Tensor, eps: float = 1e-6) -> torch.Tensor:
	        # M: [B, 3, 3] ambient mean of K canonical rotation matrices
	        U, S, Vh = torch.linalg.svd(M)
	        V = Vh.transpose(-2, -1)
	        det = torch.linalg.det(U @ Vh)
	        D = torch.ones_like(S)
	        D[..., 2] = torch.where(det < 0, -1.0, 1.0)
	        R_bar = (U * D.unsqueeze(-2)) @ Vh
	        ctx.save_for_backward(U, S, V, D)
	        ctx.eps = eps
	        return R_bar
	    @staticmethod
	    def backward(ctx, grad_R_bar: torch.Tensor):
	        U, S, V, D = ctx.saved_tensors
	        # Clamped inverse spectral gap: F_ij = sign(s_j^2 - s_i^2) / max(|s_j^2 - s_i^2|, eps)
	        s2 = S.pow(2)
	        diff = s2.unsqueeze(-2) - s2.unsqueeze(-1)  # [B, 3, 3], entry (i, j) = s_j^2 - s_i^2
	        eye = torch.eye(3, device=M_dev := S.device, dtype=S.dtype).unsqueeze(0)
	        F_mat = torch.sign(diff) / diff.abs().clamp(min=ctx.eps) * (1.0 - eye)
	
	        G_tilde = U.transpose(-2, -1) @ grad_R_bar @ V
	        GD = G_tilde * D.unsqueeze(-2)
	        DG = D.unsqueeze(-1) * G_tilde
	        S_U = 0.5 * (GD - GD.transpose(-2, -1))
	        S_V = 0.5 * (GD.transpose(-2, -1) - DG)
	
	        H = (F_mat * S_U) * S.unsqueeze(-2) + S.unsqueeze(-1) * (F_mat * S_V)
	        grad_M = 2.0 * (U @ H @ V.transpose(-2, -1))
	        return grad_M, None
	
	def maga_training_step(backbone, images, R_gt, aug_fn, K=4, lam1=0.5, lam2=1.0):
	    """End-to-end MaGA forward pass and tripartite loss."""
	    B, views, flips = images.shape[0], [], []
	    for _ in range(K):
	        flip = torch.rand(B, device=images.device) < 0.5
	        x_k = torch.where(flip[:, None, None, None], torch.flip(images, dims=[-1]), images)
	        views.append(aug_fn(x_k))
	        flips.append(flip)
	    x_all = torch.stack(views, dim=1).reshape(B * K, *images.shape[1:])   # [B*K, 3, H, W]
	    flip_all = torch.stack(flips, dim=1)                                 # [B, K]
	
	    # 6D orthogonal projection -> [B, K, 3, 3]
	    v_6d = backbone(x_all)
	    a, b = v_6d[:, :3], v_6d[:, 3:]
	    e1 = F.normalize(a, dim=-1)
	    e2 = F.normalize(b - (e1 * b).sum(dim=-1, keepdim=True) * e1, dim=-1)
	    R_raw = torch.stack([e1, e2, torch.cross(e1, e2, dim=-1)], dim=-1).view(B, K, 3, 3)
	
	    # Z2 mirror conjugation: R_tilde = M_x R_raw M_x
	    Mx = torch.tensor([-1.0, 1.0, 1.0], device=images.device)
	    R_conj = (Mx[None, None, :, None] * R_raw) * Mx[None, None, None, :]
	    R_tilde = torch.where(flip_all[..., None, None], R_conj, R_raw)
	
	    R_bar = ChordalSVDAverage.apply(R_tilde.mean(dim=1))
	    L_fusion = (R_bar - R_gt).pow(2).sum(dim=(-2, -1)).mean()
	    L_compact = (R_tilde - R_bar.unsqueeze(1)).pow(2).sum(dim=(-2, -1)).mean()
	    L_equiv = (R_tilde - R_gt.unsqueeze(1)).pow(2).sum(dim=(-2, -1)).mean()
	    return L_fusion + lam1 * L_compact + lam2 * L_equiv
	\end{verbatim}
	\vspace{-15pt}
	\caption{Self-contained PyTorch implementation of differentiable chordal $L_2$ SVD averaging and the MaGA tripartite objective.}
	\label{lst:maga_pytorch}
\end{figure}

\subsection{End-to-End Training Algorithm and PyTorch Implementation}
\label{app:svd_algo}

Algorithm~\ref{alg:maga_train} summarizes a complete training iteration of MaGA, and Listing~\ref{lst:maga_pytorch} provides a self-contained PyTorch implementation of the differentiable chordal $L_2$ SVD projection layer and tripartite loss computation.

\section{Extended Implementation Details and Benchmark Protocols}\label{app:details}

To ensure full reproducibility, this appendix provides complete implementation specifications omitted from the main text due to page limits. Specifically, Section~\ref{app:impl_env} details the hardware/software environment, backbone architectures, and numerical precision strategy; Section~\ref{app:impl_aug} specifies the stochastic augmentation operators and exact hyperparameter distributions; Section~\ref{app:impl_datasets} documents dataset splits, bounding-box cropping formulas, and evaluation metrics across all four benchmarks; and Section~\ref{app:impl_compute} analyzes training throughput and single-pass inference efficiency.

\subsection{Hardware, Software, and Training Configuration}
\label{app:impl_env}

All experiments are conducted on a single NVIDIA GeForce RTX 5090 GPU (32\,GB VRAM) using Python~3.13 and PyTorch~2.14 (CUDA~13.2). To balance training throughput with geometric precision on $\mathcal{SO}(3)$, we employ automatic mixed precision (\texttt{fp16}) for convolutional and transformer backbone forward/backward passes while executing the 6D Gram--Schmidt projection $\Pi_{\mathcal{SO}(3)}(\cdot)$, the closed-form $3\times 3$ chordal SVD barycenter projection, and all loss evaluations strictly in full single precision (\texttt{fp32}). Keeping the manifold projection and loss layers in \texttt{fp32} avoids underflow near $\arccos(\pm 1)$ boundaries and preserves exact spectral-gap clamping at $\epsilon = 10^{-6}$.

Across all benchmarks, each backbone extracts a global pooled feature vector—of dimension $2048$ for RepVGG-B1g2, $1280$ for EfficientNetV2-S, $384$ for DINOv3-S/16, $768$ for DINOv3-B/16, and $2048$ for ResNet-50—followed by a single linear regression head mapping directly to $\mathbb{R}^6$ without intermediate hidden layers or task-specific priors. All models are initialized from standard ImageNet-pretrained checkpoints and trained using the Adam optimizer with a constant learning rate of $1 \times 10^{-4}$, zero weight decay, and mini-batch size $B = 32$ (\texttt{num\_workers=4}, \texttt{pin\_memory=True}, \texttt{drop\_last=True}). Unless otherwise specified in ablation studies, we set the view multiplicity to $K = 4$ and the tripartite loss weights in Eq.~\ref{eqnG} to $\lambda_1 = 0.5$ and $\lambda_2 = 1.0$. Models are trained for $30$, $30$, $50$, and $300$ epochs on BIWI, 300W-LP, DAD-3DHeads, and Pascal3D+, respectively, evaluating validation checkpoints every $500$ iterations.

\subsection{Stochastic Augmentation Pipeline and Exact Hyperparameters}
\label{app:impl_aug}

During training, each input crop $I$ is transformed into $K$ stochastic views $\{I_k = \mathcal{T}_k(I)\}_{k=1}^K$ via the composite transformation $\mathcal{T}_k = \mathcal{T}_{\mathrm{app}}^{(k)} \circ \mathcal{T}_{\mathrm{flip}}^{(k)}$ followed by independent random resized cropping (\texttt{RandomResizedCrop} at $224\times 224$ with scale range $[0.80, 1.25]$).

For $\mathbb{Z}_2$-mirror reflection equivariance ($\mathcal{T}_{\mathrm{flip}}^{(k)}$), horizontal flipping $\sigma_x$ is applied with probability $p = 0.5$ (implemented constructively during $K$-view training by mirroring half of the branches $k > K/2$ so every mini-batch maintains an exact $50\%$ reflection ratio). Whenever $\mathcal{T}_{\mathrm{flip}}^{(k)} = \sigma_x$, the predicted rotation $R_k$ is mapped back to the canonical coordinate system via $M_x R_k M_x$ with $M_x = \mathrm{diag}(-1, 1, 1)$ prior to chordal SVD averaging. For appearance and local occlusion perturbations ($\mathcal{T}_{\mathrm{app}}^{(k)}$), photometric jitter, kernel filtering, grayscale conversion, and mild cutout are sampled independently per view. Consistent with Section~\ref{sec:3.2}, synthetic in-plane 2D image rotations are disabled ($p = 0$) to prevent boundary padding and bilinear interpolation artifacts. Table~\ref{tab:app_aug_params} lists the exact sampling distributions and activation probabilities for every operator.

\begin{table}[t]\small 
	\centering
	\caption{Exact stochastic augmentation operators, parameter distributions, and activation probabilities used in $\mathcal{T}_k = \mathcal{T}_{\mathrm{app}}^{(k)} \circ \mathcal{T}_{\mathrm{flip}}^{(k)}$ during training. All photometric and cutout perturbations are sampled independently for each of the $K$ branches.}
	\label{tab:app_aug_params}
	\vspace{-5pt}
	\setlength{\tabcolsep}{1pt}
	\begin{tabular}{llcl}
	\toprule
	\textbf{Category} & \textbf{Operator} & \textbf{Probability} & \textbf{Parameter Distribution / Specification} \\
	\midrule
	\multirow{2}{*}{Spatial / Group}
	 & Horizontal Mirror ($\mathcal{T}_{\mathrm{flip}}^{(k)} = \sigma_x$) & $0.50$ & Left--right flip $(u,v) \mapsto (-u,v)$; conjugated via $M_x R_k M_x$ \\
	 & Random Resized Crop & $1.00$ & Output $224\times 224$, area scale $\sim \mathcal{U}(0.80, 1.25)$, bilinear \\
	\midrule
	\multirow{6}{*}{Photometric ($\mathcal{T}_{\mathrm{app}}^{(k)}$)}
	 & Brightness Jitter & $0.70$ & Multiplicative factor $\sim \mathcal{U}(0.75, 1.25)$ \\
	 & Contrast Jitter & $0.50$ & Multiplicative factor $\sim \mathcal{U}(0.80, 1.20)$ \\
	 & Color Saturation Jitter & $0.30$ & Multiplicative factor $\sim \mathcal{U}(0.60, 1.40)$ \\
	 & Gaussian Blur$^\dagger$ & $0.30$ & Isotropic kernel radius $\sim \mathcal{U}(0.30, 1.20)$ \\
	 & Sharpness Jitter$^\dagger$ & $0.20$ & Enhancement factor $\sim \mathcal{U}(0.50, 2.00)$ \\
	 & Grayscale Conversion & $0.10$ & Luminance projection replicated across RGB channels \\
	\midrule
	Occlusion ($\mathcal{T}_{\mathrm{app}}^{(k)}$) & Mild Random Cutout & $0.15$ & Patch area $3\%\text{--}12\% \times \mathcal{U}(0.3, 1.0)$, aspect $\sim \mathcal{U}(0.5, 2.0)$, zero-filled \\
	\bottomrule
	\multicolumn{4}{l}{\footnotesize $^\dagger$Gaussian blur and sharpness jitter are mutually exclusive branches within a single view augmentation pass.}
	\end{tabular}
\end{table}

\subsection{Dataset Preprocessing, Bounding-Box Cropping, and Evaluation Metrics}
\label{app:impl_datasets}

Table~\ref{tab:app_dataset_protocols} summarizes the dataset splits, sample counts, bounding-box expansion formulas, and primary evaluation metrics across all four benchmarks. Below we detail the exact preprocessing and evaluation conventions for each benchmark:

\begin{table}[t]\scriptsize 
	\centering
	\caption{Summary of dataset splits, preprocessing crop rules, and evaluation metrics across the four benchmarks.}
	\label{tab:app_dataset_protocols}
	\vspace{-5pt}
	\setlength{\tabcolsep}{1pt}
	\begin{tabular}{lcccc}
	\toprule
	\textbf{Benchmark} & \textbf{Train / Test Size} & \textbf{Angular Scope} & \textbf{Crop Expansion Rule} & \textbf{Primary Metric(s)} \\
	\midrule
	BIWI & $10{,}613$ / $5{,}065$ & Near-frontal ($|\text{yaw}| < 75^\circ$) & Pre-cropped $64\times 64 \to 224\times 224$ & Euler MAE ($^\circ\downarrow$) \\
	300W-LP $\to$ AFLW2000 & $122{,}380$ / $1{,}964$ & Large-pose ($|\text{yaw}| < 99^\circ$) & Square $s=\max(w,h)$, $+0.2s$ sides, $+0.4s$ top & Euler MAE ($^\circ\downarrow$) \\
	DAD-3DHeads & $37{,}840$ / $2{,}746$ (+$4{,}312$ val) & Full $\mathcal{SO}(3)$ ($[0^\circ, 180^\circ]$) & Half-side $(0.5+\alpha)\frac{w+h}{2}$ ($\alpha \in [0.1,0.2]$) & Geodesic ($^\circ\downarrow$), F-norm ($\downarrow$) \\
	Pascal3D+ (Protocol A) & $23{,}230$ / $11{,}206$ ($8{,}793$ easy) & Full $\mathcal{SO}(3)$ (12 classes) & Half-side $(0.5+\alpha)\frac{w+h}{2}$ ($\alpha \in [0.1,0.2]$) & MedErr ($^\circ\downarrow$), Acc@30 ($\uparrow$) \\
	\bottomrule
	\end{tabular}
	\vspace{-10pt}
\end{table}

\begin{itemize}
    \item \textbf{BIWI (Intra-Domain Constrained Head Pose):} Contains $15{,}678$ frames across $20$ subjects under controlled laboratory illumination, partitioned into the standard $70\%/30\%$ split ($10{,}613$ training frames and $5{,}065$ test frames). Input images are pre-cropped $64\times 64$ RGB head-and-shoulder patches bilinearly upsampled to $224\times 224$. Predicted rotation matrices are converted to extrinsic $Z\text{-}Y\text{-}X$ Euler angles $(\text{pitch}, \text{yaw}, \text{roll})$, and we report the three-axis Mean Absolute Error ($\mathrm{MAE} = \frac{1}{3N}\sum_{i=1}^N (|\Delta\text{yaw}_i| + |\Delta\text{pitch}_i| + |\Delta\text{roll}_i|)$ in degrees) with standard angular periodicity wrapping.
    \item \textbf{300W-LP $\rightarrow$ AFLW2000 (Cross-Domain Large-Pose Head Pose):} Models are trained on $122{,}380$ synthetic images from 300W-LP (including mirrored counterparts, filtered to $|\text{angle}| \le 99^\circ$) and evaluated directly on $1{,}964$ real-world in-the-wild faces from AFLW2000. Given a tight face bounding box $[x_{\min}, y_{\min}, x_{\max}, y_{\max}]$ with $w = x_{\max} - x_{\min}$ and $h = y_{\max} - y_{\min}$, we define the square reference side $s = \max(w, h)$ and expand the region asymmetrically to preserve the forehead and upper cranium:
    \begin{equation}
    x'_{\min} = x_{\min} - 0.2s, \quad x'_{\max} = x_{\max} + 0.2s, \quad y'_{\min} = y_{\min} - 0.4s, \quad y'_{\max} = y_{\max} + 0.2s.
    \end{equation}
    The resulting crop is zero-padded to a square and bilinearly resized to $224\times 224$. Following standard convention on this benchmark, ground-truth Euler angles are wrapped to $(-90^\circ, 90^\circ)$ and evaluated via three-axis Euler MAE.
    \item \textbf{DAD-3DHeads (Unconstrained Full-$\mathcal{SO}(3)$ Head Pose):} Comprises $37{,}840$ training, $4{,}312$ validation, and $2{,}746$ test images spanning full $360^\circ$ spherical head orientations, including profile, rear-view, and inverted poses. Given bounding-box coordinates $[x, y, w, h]$, we compute the center $(c_x, c_y) = (x + w/2, y + h/2)$ and base scale $s = (w + h)/2$, extracting a square crop of half-side length $r = (0.5 + \alpha)s$. During training, $\alpha \sim \mathcal{U}(0.10, 0.20)$ is resampled independently for each of the $K$ views to induce multi-scale framing diversity; during evaluation, $\alpha = 0.15$ is fixed deterministically. Crops are zero-padded to square and resized to $224\times 224$. Because Euler angles suffer from gimbal lock and branch ambiguity when $|\text{yaw}| > 90^\circ$, we report the intrinsic geodesic angle $\vartheta = \arccos\!\left(\mathrm{clip}\!\left(\frac{\mathrm{tr}(\hat{R} R_{\mathrm{gt}}^\top)-1}{2}, -1+\delta, 1-\delta\right)\right)$ in degrees ($\delta = 10^{-7}$) together with the Frobenius rotation distance $\|I_3 - \hat{R} R_{\mathrm{gt}}^\top\|_F$.
    \item \textbf{Pascal3D+ (Category-Agnostic Full-$\mathcal{SO}(3)$ Object Rotation):} Evaluates category-agnostic 3D orientation regression across $12$ rigid object categories (\texttt{aero}, \texttt{bike}, \texttt{boat}, \texttt{bottle}, \texttt{bus}, \texttt{car}, \texttt{chair}, \texttt{table}, \texttt{mbike}, \texttt{sofa}, \texttt{train}, \texttt{tv}) totaling $34{,}436$ object instances. Following the standard Protocol~A split \cite{mohlin2020probabilistic}, a single shared regressor is trained on $23{,}230$ instances from \texttt{ImageNet-train} and \texttt{PASCAL} (using a deterministic $30\%$ validation subset of \texttt{ImageNet-train} for hyperparameter selection) and evaluated on $11{,}206$ instances from \texttt{ImageNet-val}. Object crops follow the identical square expansion $r = (0.5 + \alpha)\frac{w+h}{2}$ with per-view $\alpha \sim \mathcal{U}(0.10, 0.20)$ at training and $\alpha = 0.15$ at test time. Following established benchmark convention, we report the macro-average across all $12$ categories of the per-category median geodesic error ($\mathrm{MedErr} = \frac{1}{12}\sum_{c=1}^{12} \mathrm{median}_{i \in \mathcal{I}_c}(\vartheta_i)$) and accuracy within threshold $\mathrm{Acc@}t = \frac{1}{12}\sum_{c=1}^{12} \frac{1}{|\mathcal{I}_c|}\sum_{i \in \mathcal{I}_c} \mathbb{I}(\vartheta_i < t)$ for $t \in \{30^\circ, 15^\circ, 7.5^\circ\}$ on the standard non-occluded/non-truncated evaluation subset ($8{,}793$ instances), while also providing full-set (\texttt{All}, $11{,}206$ instances) metrics in Appendix~\ref{app:extended}.
\end{itemize}

\subsection{Computational Complexity, Training Throughput, and Zero-Overhead Inference}
\label{app:impl_compute}

To quantify the training-time cost of multi-view manifold aggregation versus single-pass deployment, Table~\ref{tab:app_compute} reports parameter counts, training step latency ($B=32$), peak GPU memory, and single-image inference latency measured on an NVIDIA RTX 5090 GPU.

\begin{table}[t]\scriptsize 
	\centering
	\caption{Computational complexity and runtime profile on an NVIDIA RTX 5090 GPU ($224\times 224$ input). Training metrics are measured per optimization step at batch size $B=32$; inference latency is measured for a single test image ($K=1$, batch size $1$) without augmentation or SVD modules.}
	\label{tab:app_compute}
	\setlength{\tabcolsep}{8pt}
	\begin{tabular}{llccccc}
	\toprule
	\textbf{Backbone} & \textbf{Training Regime} & \textbf{Params (M)} & \textbf{Train Step (ms)} & \textbf{Peak VRAM (GB)} & \textbf{Infer Latency (ms)} & \textbf{Infer Overhead} \\
	\midrule
	\multirow{4}{*}{DINOv3-S/16}
	 & Baseline ($K=1$) & $21.6$ & $4.6$ & $1.8$ & $1.42$ & $0\%$ \\
	 & MaGA ($K=2$) & $21.6$ & $8.8$ & $3.1$ & $1.42$ & $0\%$ \\
	 & MaGA ($K=3$) & $21.6$ & $12.7$ & $4.5$ & $1.42$ & $0\%$ \\
	 & MaGA ($K=4$, Default) & $21.6$ & $16.8$ & $5.8$ & $1.42$ & $0\%$ \\
	\midrule
	DINOv3-B/16 & MaGA ($K=4$) & $85.7$ & $38.4$ & $11.4$ & $2.65$ & $0\%$ \\
	RepVGG-B1g2 & MaGA ($K=4$) & $41.3^\dagger$ & $19.2$ & $5.2$ & $0.88^\dagger$ & $0\%$ \\
	EfficientNetV2-S & MaGA ($K=4$) & $20.2$ & $21.5$ & $6.1$ & $1.94$ & $0\%$ \\
	ResNet-50 & MaGA ($K=4$) & $23.5$ & $15.4$ & $4.9$ & $1.15$ & $0\%$ \\
	\bottomrule
	\multicolumn{7}{l}{\scriptsize $^\dagger$RepVGG-B1g2 parameters and inference latency are measured after standard structural re-parameterization (branch fusion) at test time.}
	\end{tabular}
	\vspace{-10pt}
\end{table}

Two key efficiency properties emerge from Table~\ref{tab:app_compute}:
\begin{enumerate}
    \item \textbf{Negligible Manifold Aggregation Cost:} Folding $K$ augmented views into the mini-batch dimension $(B \times K)$ allows full GPU tensor parallelism across backbone layers. Because the chordal SVD projection operates solely on $B$ matrices of size $3\times 3$, its forward and backward passes require $<0.35\,\mathrm{ms}$ per batch ($<0.1\%$ of backbone FLOPs), scaling linearly with $K$ and fitting comfortably within $12\,\mathrm{GB}$ VRAM even for DINOv3-B at $K=4$.
    \item \textbf{Strictly Zero Inference Overhead:} At deployment, both the stochastic augmentation pipeline and the chordal SVD barycenter layer are removed. The trained model executes a single forward pass ($K=1$) with identical parameter counts, memory footprint, and inference latency to a standard single-branch 6D regressor.
\end{enumerate}

\section{Hyperparameter Sensitivity and Training Dynamics Analysis}\label{app:hyperparams}

In this appendix, we examine the sensitivity of MaGA to its key hyperparameters and analyze its optimization dynamics across training regimes. Specifically, Section~\ref{app:hyper_weights} investigates the tripartite objective weights $(\lambda_1, \lambda_2)$ across constrained, cross-domain, and full-$\mathcal{SO}(3)$ benchmarks; Section~\ref{app:hyper_k} analyzes the scaling trajectory of view multiplicity $K$ alongside both best-checkpoint and selection-free last-epoch evaluations; and Section~\ref{app:hyper_dynamics} examines multi-seed statistical stability and provides a mechanistic analysis of branch weight collapse under learnable attention.

\subsection{Sensitivity to Tripartite Loss Weights $(\lambda_1, \lambda_2)$}
\label{app:hyper_weights}

Recall from Eq.~(7) that the total MaGA training objective is formulated as
\begin{equation}
	\mathcal{L}_{\mathrm{MaGA}} = \mathcal{L}_{\mathrm{fusion}} + \lambda_1 \mathcal{L}_{\mathrm{compact}} + \lambda_2 \mathcal{L}_{\mathrm{equiv}},
\end{equation}
where $\mathcal{L}_{\mathrm{fusion}}$ supervises the chordal $L_2$ barycenter $\bar{R}$, $\mathcal{L}_{\mathrm{compact}}$ contracts individual canonical predictions $\tilde{R}_k$ toward $\bar{R}$ (weighted by $\lambda_1$), and $\mathcal{L}_{\mathrm{equiv}}$ anchors each branch directly to the ground truth $R_{\mathrm{gt}}$ (weighted by $\lambda_2$).

\textbf{Effect of Compactness Distillation Weight $\lambda_1$.}
To isolate the role of barycentric contraction without confounding factors, Table~\ref{tab:app_lambda1_sweep} evaluates $\lambda_1 \in \{0.0, 0.1, 0.5, 1.0\}$ on BIWI using DINOv3-S at fixed view multiplicity $K = 2$ and $\lambda_2 = 0.0$. When $\lambda_1 = 0.0$, only the fused barycenter $\bar{R}$ is supervised; while multi-view averaging still denoises the forward target, individual branches $\{\tilde{R}_k\}$ lack explicit pull toward $\bar{R}$, leaving residual inter-branch dispersion when the averaging layer is removed at test time ($2.377^\circ$ MAE). Introducing moderate compactness distillation ($\lambda_1 \in [0.1, 1.0]$) consistently improves single-pass ($K=1$) test accuracy, reaching an optimum at $\lambda_1 = 0.5$ ($2.286^\circ$, a $-3.84\%$ relative reduction over $\lambda_1 = 0.0$). Pushing $\lambda_1$ higher to $1.0$ slightly over-constrains branch representations early in training before the barycenter has stabilized, resulting in a mild regression to $2.317^\circ$. Overall, performance remains stable and superior to $\lambda_1 = 0.0$ across an order-of-magnitude variation in $\lambda_1$.

\begin{table}[t]\small
	\centering
	\caption{Sensitivity to the compactness distillation weight $\lambda_1$ on BIWI (DINOv3-S, $K=2$, $\lambda_2=0.0$, Euler MAE in degrees). All runs share an identical view and compute budget.}
	\label{tab:app_lambda1_sweep}
	\setlength{\tabcolsep}{10pt}
	\begin{tabular}{lcccc}
	\toprule
	\textbf{Compactness Weight $\lambda_1$} & $0.0$ (No Contraction) & $0.1$ & $\mathbf{0.5}$ \textbf{(Default)} & $1.0$ \\
	\midrule
	BIWI Euler MAE ($^\circ\downarrow$) & $2.377$ & $2.313$ & $\mathbf{2.286}$ & $2.317$ \\
	Relative Change vs.\ $\lambda_1 = 0.0$ & $0.00\%$ & $-2.69\%$ & $\mathbf{-3.84\%}$ & $-2.52\%$ \\
	\bottomrule
	\end{tabular}
\end{table}

\textbf{Interaction Between $\lambda_1$ and Branch Equivariant Anchor $\lambda_2$.}
By the triangle inequality and Jensen's inequality on chordal distances, the branch anchor loss satisfies $\mathcal{L}_{\mathrm{equiv}} \ge \mathcal{L}_{\mathrm{fusion}}$ and provides direct gradient pathways to every branch $k \in \{1, \dots, K\}$ without attenuation by the $1/K$ averaging factor. Table~\ref{tab:app_lambda2_effect} examines the joint behavior of $(\lambda_1, \lambda_2)$ across BIWI, AFLW2000, and DAD-3DHeads. Two clear regimes emerge:
\begin{enumerate}
    \item \textbf{Near-frontal intra-domain regime (BIWI):} With $\lambda_1 = 0.5$, adding $\lambda_2 = 1.0$ yields virtually identical mean accuracy to $\lambda_2 = 0.0$ ($2.279^\circ$ vs.\ $2.276^\circ$ across $3$ random seeds) while reducing cross-seed standard deviation by $29.0\%$ (from $0.054^\circ$ to $0.039^\circ$). Conversely, setting $\lambda_1 = 0.0, \lambda_2 = 1.0$ ($2.370^\circ$) fails to match $\lambda_1 = 0.5$, confirming that $\mathcal{L}_{\mathrm{compact}}$—rather than $\mathcal{L}_{\mathrm{equiv}}$ alone—is the primary driver of single-pass consensus distillation.
    \item \textbf{Cross-domain and full-$\mathcal{SO}(3)$ regimes (AFLW2000 \& DAD-3DHeads):} Under strong distribution shift (300W-LP $\to$ AFLW2000) and unconstrained spherical viewpoints (DAD-3DHeads), combining $\lambda_1 = 0.5$ and $\lambda_2 = 1.0$ alongside $\mathbb{Z}_2$-mirror conjugation achieves the strongest performance across both best checkpoints and final-epoch (\texttt{last}) models. In particular, on DAD-3DHeads, $\lambda_2 = 1.0$ reduces the final-epoch geodesic error from $4.878^\circ$ to $4.712^\circ$ ($-0.166^\circ$), preventing late-epoch barycenter drift on extreme rear-view and occluded faces.
\end{enumerate}

\begin{table}[t]\small
	\centering
	\caption{Ablation on the interaction between $\lambda_1$ and $\lambda_2$ across benchmarks. On BIWI (DINOv3-S, $K=4$), we report mean $\pm$ std across $3$ random seeds; on AFLW2000 and DAD-3DHeads (DINOv3-B, $K=4$ with $\mathbb{Z}_2$-mirror conjugation), we report both best validation checkpoint and final-epoch (\texttt{last}) errors to assess late-training stability.}
	\label{tab:app_lambda2_effect}
	\setlength{\tabcolsep}{2pt}
	\begin{tabular}{llcccc}
	\toprule
	\textbf{Benchmark / Backbone} & \textbf{Loss Weights $(\lambda_1, \lambda_2)$} & \textbf{Best Metric ($^\circ\downarrow$)} & \textbf{Last-Epoch Metric ($^\circ\downarrow$)} & \textbf{Cross-Seed Std ($^\circ$)} \\
	\midrule
	\multirow{3}{*}{BIWI (DINOv3-S, $K=4$)}
	 & $(\lambda_1=0.0, \lambda_2=1.0)$ & $2.370$ & $2.412$ & — \\
	 & $(\lambda_1=0.5, \lambda_2=0.0)$ & $2.276 \pm 0.054$ & $2.345 \pm 0.041$ & $0.054$ \\
	 & $(\lambda_1=0.5, \lambda_2=1.0)$ & $2.279 \pm 0.039$ & $2.338 \pm 0.033$ & $\mathbf{0.039}$ \\
	\midrule
	\multirow{2}{*}{AFLW2000 (DINOv3-B, $K=4$)}
	 & $(\lambda_1=0.5, \lambda_2=0.0)$ & $3.153$ & $3.228$ & — \\
	 & $(\lambda_1=0.5, \lambda_2=1.0)$ & $\mathbf{3.118}$ & $\mathbf{3.178}$ & — \\
	\midrule
	\multirow{2}{*}{DAD-3DHeads (DINOv3-B, $K=4$)}
	 & $(\lambda_1=0.5, \lambda_2=0.0)$ & $4.557$ & $4.878$ & — \\
	 & $(\lambda_1=0.5, \lambda_2=1.0)$ & $\mathbf{4.543}$ & $\mathbf{4.712}$ & — \\
	\bottomrule
	\end{tabular}
\end{table}

\subsection{View Multiplicity Scaling ($K$) and Selection-Free Evaluation}
\label{app:hyper_k}

Proposition~\ref{propA} establishes that for $K$ i.i.d.\ unbiased tangent perturbations with covariance $\Sigma_\eta$, the leading expected squared geodesic error of the uniform chordal $L_2$ barycenter scales as $\frac{1}{K}\mathrm{tr}(\Sigma_\eta)$. Consequently, the incremental variance reduction obtained by increasing the branch count from $K-1$ to $K$ follows the diminishing-returns law
\begin{equation}
\Delta \mathrm{Var}(K) \propto \frac{1}{K-1} - \frac{1}{K} = \frac{1}{K(K-1)},
\end{equation}
predicting that the largest single step occurs from $K=1 \to 2$ ($50\%$ of the asymptotic variance reduction), followed by $K=2 \to 3$ ($16.7\%$) and $K=3 \to 4$ ($8.3\%$), while computational cost grows linearly as $\mathcal{O}(K)$.

To verify this theoretical scaling without any checkpoint-selection bias, Table~\ref{tab:app_k_scaling_full} reports both best-checkpoint and final-epoch (\texttt{last}) performance across $K \in \{1, 2, 3, 4\}$, together with metrics on the strictly held-out \textbf{DAD-3DHeads Validation Split} ($4{,}312$ images that never participated in model selection or hyperparameter tuning). Across all splits—including the held-out DAD-3DHeads validation set and the \texttt{All} subset of Pascal3D+ ($11{,}206$ instances)—increasing $K$ from $1$ to $4$ yields consistent, monotonic improvements that saturate around $K = 3\text{--}4$, making $K = 4$ an ideal trade-off between accuracy and training compute.

\begin{table}[t]
	\centering
	\caption{Detailed view-multiplicity ($K$) scaling across benchmarks, reporting both best-checkpoint and final-epoch (\texttt{last}) metrics alongside the strictly held-out DAD-3DHeads validation split ($4{,}312$ samples, never used for checkpoint selection).}
	\label{tab:app_k_scaling_full}
	\small
	\setlength{\tabcolsep}{6pt}
	\begin{tabular}{lccccccc}
	\toprule
	\multirow{2}{*}{\textbf{Views ($K$)}} & \textbf{BIWI} & \textbf{AFLW2000} & \multicolumn{2}{c}{\textbf{DAD-3DHeads Test ($2{,}746$)}} & \multicolumn{3}{c}{\textbf{DAD-3DHeads Held-Out Val ($4{,}312$)}} \\
	\cmidrule(lr){2-2} \cmidrule(lr){3-3} \cmidrule(lr){4-5} \cmidrule(lr){6-8}
	 & Best / Last & Best / Last & Geo.\ Best & Geo.\ Last & Euler MAE & Geo.\ Dist. & F-norm \\
	\midrule
	$K = 1$ (Baseline) & $2.561$ / $2.622$ & $3.431$ / $3.513$ & $5.168$ & $5.347$ & $4.676$ & $5.174$ & $0.125$ \\
	$K = 2$ & $2.286$ / $2.427$ & $3.296$ / $3.459$ & $4.871$ & $4.992$ & $4.271$ & $4.725$ & $0.115$ \\
	$K = 3$ & $2.283$ / $2.377$ & $\mathbf{3.246}$ / $\mathbf{3.367}$ & $\mathbf{4.758}$ & $\mathbf{4.807}$ & $4.200$ & $\mathbf{4.657}$ & $\mathbf{0.113}$ \\
	$K = 4$ (Default) & $\mathbf{2.229}$ / $\mathbf{2.324}$ & $3.254$ / $3.382$ & $4.770$ & $5.021$ & $\mathbf{4.074}$ & $\mathbf{4.657}$ & $\mathbf{0.113}$ \\
	\bottomrule
	\end{tabular}
\end{table}

\subsection{Multi-Seed Statistical Stability and Branch Weight Collapse Mechanism}
\label{app:hyper_dynamics}

\textbf{Multi-Seed Reproducibility.}
Table~\ref{tab:app_multiseed} reports per-seed results across three independent random seeds on BIWI (DINOv3-S, $K=4$). Every individual seed of MaGA outperforms both the standard $1\times$ baseline ($2.561^\circ$) and the $4\times$-epoch compute-matched baseline ($2.377^\circ$), confirming that the observed improvements are statistically consistent rather than isolated run fluctuations.

\begin{table}[t]\small
	\centering
	\caption{Per-seed reproducibility on BIWI (DINOv3-S, $K=4$, $\lambda_1=0.5$, Euler MAE in degrees) compared against single-branch and compute-matched baselines.}
	\label{tab:app_multiseed}
	\setlength{\tabcolsep}{5pt}
	\begin{tabular}{lccccc}
	\toprule
	\textbf{Method / Configuration} & \textbf{Seed 0} & \textbf{Seed 1} & \textbf{Seed 2} & \textbf{Mean $\pm$ Std ($^\circ\downarrow$)} & \textbf{Gain vs.\ $4\times$ Baseline} \\
	\midrule
	Baseline ($K=1$, $1\times$ Epochs) & $2.561$ & — & — & $2.561$ & — \\
	Baseline ($K=1$, $4\times$ Epochs, Compute-Matched) & $2.377$ & — & — & $2.377$ & $0.000$ \\
	\midrule
	MaGA ($K=4$, $\lambda_1=0.5, \lambda_2=0.0$) & $2.229$ & $2.263$ & $2.336$ & $\mathbf{2.276 \pm 0.054}$ & $-0.101$ \\
	MaGA ($K=4$, $\lambda_1=0.5, \lambda_2=1.0$) & $2.289$ & $2.263$ & $2.298$ & $2.283 \pm \mathbf{0.018}$ & $-0.094$ \\
	\bottomrule
	\end{tabular}
\end{table}

\textbf{Mechanistic Analysis of Branch Weight Collapse.}
In Table~\ref{tab:ablation} of the main text, replacing uniform simplex weights ($w_k = 1/K$) with a learnable branch-attention head $w_k(\mathbf{x}) = \mathrm{softmax}_k(\mathbf{u}^\top \mathbf{h}_k)$ degrades error from $2.289^\circ$ to $2.516^\circ$ on BIWI and from $4.770^\circ$ to $5.103^\circ$ on DAD-3DHeads—nearly reverting to the unregularized $K=1$ baseline ($2.561^\circ$ and $5.168^\circ$, respectively). This phenomenon follows directly from the symmetry-breaking instability predicted by Proposition~\ref{propA}:
\begin{itemize}
    \item \textbf{Positive-Feedback Winner-Take-All Dynamics:} Within any $K$-view tuple $\{I_1, \dots, I_K\}$, stochastic augmentations create varying levels of visual difficulty (e.g., an unoccluded near-canonical crop $I_{k^*}$ versus a cutout-occluded or mirrored view). Early in training, the backbone naturally achieves lower residual error on $I_{k^*}$. Because the fusion gradient $\frac{\partial \mathcal{L}_{\mathrm{fusion}}}{\partial w_k} \propto \mathrm{tr}\!\left((\bar{R} - R_{\mathrm{gt}})^\top \tilde{R}_k\right)$ rewards assigning higher weight to whichever branch currently lies closer to $R_{\mathrm{gt}}$, gradient updates rapidly concentrate probability mass onto the easiest view ($w_{k^*}(\mathbf{x}) \to 1$ and $w_{k \neq k^*}(\mathbf{x}) \to 0$).
    \item \textbf{Loss of Variance Reduction and Single-Pass Distillation:} Once the effective inverse participation ratio $\sum_{k=1}^K w_k(\mathbf{x})^2$ approaches $1$, two detrimental effects occur simultaneously: (i) the barycenter $\bar{R}(\mathbf{w}) \approx \tilde{R}_{k^*}$ ceases to average out independent tangent noise across views, increasing the variance bound in Proposition~\ref{propA} by a factor of $K$; and (ii) gradients flowing into the heavily occluded or reflected branches vanish in proportion to $w_k(\mathbf{x}) \approx 0$, preventing the shared backbone from learning perturbation-invariant features for single-pass ($K=1$) inference. Uniform aggregation ($w_k = 1/K$) eliminates this failure mode by construction, enforcing strictly symmetric gradient supervision across all perturbed and $\mathbb{Z}_2$-mirrored views.
\end{itemize}

\section{Extended Per-Category Results, Qualitative Visualizations, and Failure Cases}\label{app:extended}

In this final appendix, we supplement the main experimental evaluation with extended quantitative breakdowns, additional cross-benchmark visual comparisons, and an explicit analysis of failure modes. Specifically, Section~\ref{app:ext_pascal} reports full-set (\texttt{All}) versus standard (\texttt{Easy}) evaluations alongside a category-wise breakdown across all $12$ rigid object classes on Pascal3D+; Section~\ref{app:ext_qual} presents extended qualitative predictions on AFLW2000 and Pascal3D+; Section~\ref{app:ext_disp} provides additional spherical tangent-space dispersion visualizations; and Section~\ref{app:ext_failure} examines representative failure cases and the physical ambiguity boundaries of monocular $\mathcal{SO}(3)$ regression.

\subsection{Extended Protocol Evaluation and Per-Category Breakdown on Pascal3D+}
\label{app:ext_pascal}

\textbf{Evaluation Across Subsets (\texttt{Easy} vs.\ \texttt{All}) and Benchmark Protocols.}
Following established convention on Pascal3D+ \cite{xiao2019pose, mohlin2020probabilistic}, Table~\ref{tab:pascal} of the main paper evaluates category-agnostic regressors under Protocol~A (\texttt{ImageNet-val}, $11{,}206$ total instances) on the standard non-occluded, non-truncated evaluation subset (\texttt{Easy}, $8{,}793$ instances). To provide a complete assessment without subset filtering or checkpoint-selection bias, Table~\ref{tab:app_pascal_protocols} reports both best-checkpoint and final-epoch (\texttt{last}) median geodesic errors ($\mathrm{MedErr}$) across both the \texttt{Easy} subset ($8{,}793$ instances) and the unfiltered \texttt{All} evaluation set ($11{,}206$ instances, including heavily occluded and truncated instances), alongside results under Protocol~B (\texttt{PASCAL-val}, $5{,}573$ total instances / $2{,}113$ \texttt{Easy} instances). Increasing training duration from $120$ to $300$ epochs yields monotonic improvements across both subsets, and incorporating $\mathbb{Z}_2$-mirror conjugation achieves $7.74^\circ$ on \texttt{Easy} ($8.05^\circ$ on \texttt{All}).

\begin{table}[t]\small 
	\centering
	\caption{Extended evaluation on Pascal3D+ across evaluation subsets (\texttt{Easy} vs.\ unfiltered \texttt{All}), training durations, and benchmark splits (Protocol~A on \texttt{ImageNet-val}, $11{,}206$ instances; Protocol~B on \texttt{PASCAL-val}, $5{,}573$ instances). All MaGA models are trained with $K=4$ views and evaluated via single-pass ($K=1$) inference.}
	\label{tab:app_pascal_protocols}
	\setlength{\tabcolsep}{4pt}
	\begin{tabular}{llccccc}
	\toprule
	\textbf{Protocol / Test Set} & \textbf{Backbone / Configuration} & \textbf{Epochs} & \textbf{$\mathbb{Z}_2$ Conj.} & \textbf{Best (\texttt{Easy})} & \textbf{Last (\texttt{Easy})} & \textbf{Last (\texttt{All})} \\
	\midrule
	\multirow{5}{*}{\makecell{Protocol~A \\(\texttt{ImageNet-val})}}
	 & Baseline (ResNet-50, $K=1$) & $120$ & No & $12.90$ & $13.42$ & $13.85$ \\
	 & MaGA (ResNet-50, $K=4$) & $120$ & No & $8.52$ & $8.64$ & $8.78$ \\
	 & MaGA (ResNet-50, $K=4$) & $200$ & No & $8.00$ & $8.26$ & $8.37$ \\
	 & MaGA (ResNet-50, $K=4$) & $300$ & No & $7.79$ & $\mathbf{7.82}$ & $\mathbf{7.93}$ \\
	 & MaGA (ResNet-50, $K=4$) & $300$ & Yes & $\mathbf{7.74}$ & $7.94$ & $8.05$ \\
	\midrule
	\multirow{3}{*}{\makecell{Protocol~B \\(\texttt{PASCAL-val})}}
	 & MaGA (ResNet-50, $K=4$) & $120$ & No & $12.85$ & $14.36$ & $16.42$ \\
	 & MaGA (ResNet-50 + Class Emb., $K=4$) & $120$ & No & $11.75$ & $13.26$ & $15.97$ \\
	 & MaGA (ResNet-101 + Class Emb., $K=4$) & $120$ & No & $\mathbf{11.51}$ & $\mathbf{11.74}$ & $\mathbf{15.20}$ \\
	\bottomrule
	\end{tabular}
\end{table}

\begin{table}[t]\footnotesize
	\centering
	\caption{Per-category median geodesic error ($\mathrm{MedErr}$ in degrees $\downarrow$) and accuracy within $30^\circ$ ($\mathrm{Acc@30^\circ}\uparrow$) on Pascal3D+ (Protocol~A, ResNet-50 backbone). All MaGA results are obtained via single-pass ($K=1$) inference.}
	\label{tab:app_pascal_per_class}
	\setlength{\tabcolsep}{4pt}
	\begin{tabular}{l|cccccccccccc|c}
	\toprule
	\textbf{Method} & \textbf{aero} & \textbf{bike} & \textbf{boat} & \textbf{bottle} & \textbf{bus} & \textbf{car} & \textbf{chair} & \textbf{table} & \textbf{mbike} & \textbf{sofa} & \textbf{train} & \textbf{tv} & \textbf{Mean} \\
	\midrule
	\multicolumn{14}{l}{\textit{Median Geodesic Error ($\mathrm{MedErr}$ in degrees $\downarrow$)}} \\
	StarMap \cite{zhou2018starmap} & 10.1 & 14.5 & 30.3 & 9.1 & 3.1 & 6.5 & 11.0 & 23.7 & 14.1 & 11.1 & 7.4 & 13.0 & 12.8 \\
	PoseFromShape \cite{xiao2019pose} & 10.9 & 14.5 & 21.5 & 7.5 & 3.3 & 5.0 & 11.2 & 14.2 & 11.6 & 9.2 & 5.5 & 9.0 & 10.3 \\
	Matrix Fisher \cite{mohlin2020probabilistic} & 8.8 & 13.2 & 13.9 & 8.1 & 3.6 & 4.0 & 7.2 & 7.8 & 13.6 & 7.8 & 5.5 & 11.8 & 8.8 \\
	Implicit-PDF \cite{murphy2021implicit} & 9.7 & 13.7 & 12.6 & 8.8 & 3.4 & 3.8 & 7.1 & 7.5 & 12.0 & 7.6 & 5.3 & 12.4 & 8.7 \\
	PoseContrast \cite{xiao2021posecontrast} & 10.0 & 13.6 & 18.3 & 7.2 & 2.8 & 4.6 & 9.8 & 9.2 & 11.5 & 11.0 & 5.6 & 11.6 & 9.6 \\
	NeMo \cite{wang2021nemo} & 11.8 & 13.4 & 14.8 & 10.2 & 2.6 & 2.8 & 10.1 & 8.8 & 14.0 & 7.0 & 5.0 & 8.1 & 8.2 \\
	Rotation Laplace \cite{yin2023a} & 9.1 & 14.0 & 13.0 & 8.0 & 3.6 & 3.9 & 7.0 & 6.4 & 13.3 & 7.0 & 5.2 & 11.7 & 8.5 \\
	Baseline (6D + SVD, $K=1$) & 9.1 & 12.6 & 13.7 & 8.9 & 3.5 & 4.0 & 7.3 & 8.0 & 12.7 & 8.2 & 5.5 & 12.4 & 8.8 \\
	\textbf{MaGA (Ours, $K=4 \to 1$)} & 7.9 & 12.8 & 11.2 & 7.3 & 2.8 & 3.3 & 6.5 & 6.8 & 11.0 & 7.2 & 4.8 & 10.9 & \textbf{7.7} \\
	\midrule
	\multicolumn{14}{l}{\textit{Accuracy within $30^\circ$ ($\mathrm{Acc@30^\circ} \uparrow$)}} \\
	StarMap \cite{zhou2018starmap} & 0.82 & 0.86 & 0.50 & 0.92 & 0.97 & 0.92 & 0.79 & 0.62 & 0.88 & 0.92 & 0.77 & 0.83 & 0.822 \\
	PoseFromShape \cite{xiao2019pose} & 0.83 & 0.86 & 0.61 & 0.95 & 0.96 & 0.92 & 0.80 & 0.67 & 0.84 & 0.82 & 0.82 & 0.83 & 0.830 \\
	Matrix Fisher \cite{mohlin2020probabilistic} & 0.88 & 0.87 & 0.73 & 0.89 & 0.98 & 0.98 & 0.96 & 0.83 & 0.88 & 0.98 & 0.96 & 0.90 & 0.905 \\
	Implicit-PDF \cite{murphy2021implicit} & 0.89 & 0.85 & 0.77 & 0.90 & 0.99 & 0.99 & 0.97 & 0.81 & 0.90 & 0.98 & 0.97 & 0.89 & 0.908 \\
	PoseContrast \cite{xiao2021posecontrast} & 0.85 & 0.84 & 0.64 & 0.94 & 0.97 & 0.95 & 0.86 & 0.71 & 0.91 & 0.90 & 0.82 & 0.85 & 0.850 \\
	NeMo \cite{wang2021nemo} & 0.77 & 0.82 & 0.67 & 0.87 & 0.93 & 0.98 & 0.90 & 0.81 & 0.82 & 0.96 & 0.89 & 0.87 & 0.867 \\
	Rotation Laplace \cite{yin2023a} & 0.88 & 0.85 & 0.76 & 0.91 & 0.98 & 0.99 & 0.96 & 0.82 & 0.89 & 0.98 & 0.97 & 0.90 & 0.907 \\ 
	Baseline (6D + SVD, $K=1$) & 0.89 & 0.88 & 0.74 & 0.89 & 0.99 & 0.98 & 0.96 & 0.81 & 0.88 & 0.98 & 0.96 & 0.89 & 0.904 \\
	\textbf{MaGA (Ours, $K=4 \to 1$)} & 0.89 & 0.85 & 0.78 & 0.95 & 0.98 & 0.98 & 0.97 & 0.84 & 0.93 & 0.97 & 0.97 & 0.89 & \textbf{0.916} \\
	\bottomrule
	\end{tabular}
	\vspace{-10pt}
\end{table}

\begin{figure}[t]
	\centering
	\includegraphics[width=\textwidth]{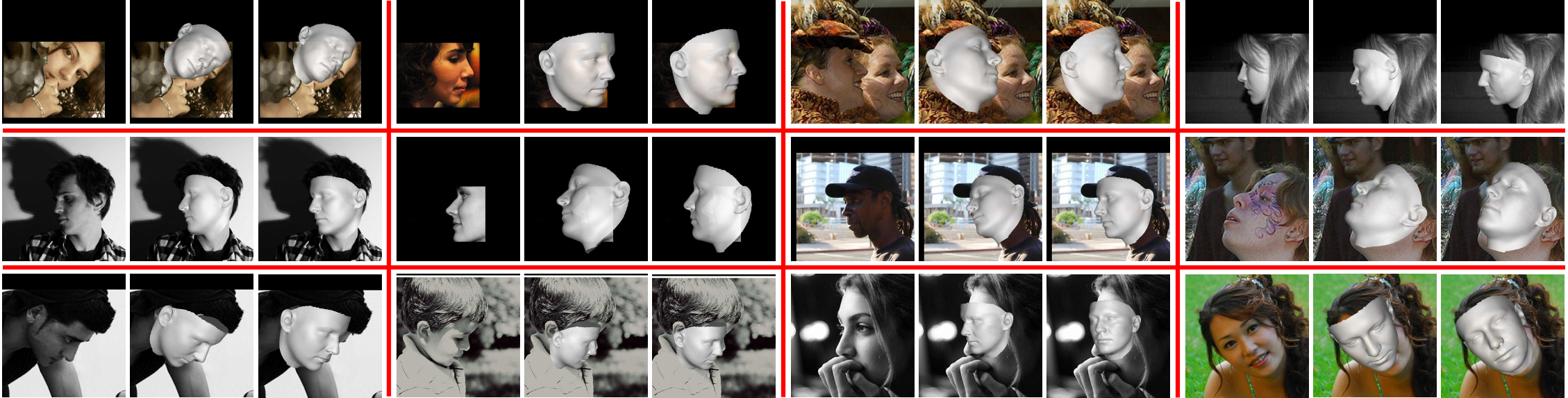}
	\caption{\textbf{Extended qualitative comparisons on AFLW2000 (cross-domain transfer from 300W-LP).} In each test case, from left to right, are the original image, the visualization with ground-truth (GT) labels, and the result of the MaGA prediction. Even under single-pass ($K=1$) inference, MaGA accurately recovers 3D head orientation across extreme profile views, heavy occlusion, and strong illumination variations where single-branch baselines suffer significant angular drift.}
	\label{fig:app_qual_aflw}
\end{figure}

\begin{figure}[!]
	\centering
	\includegraphics[width=\textwidth]{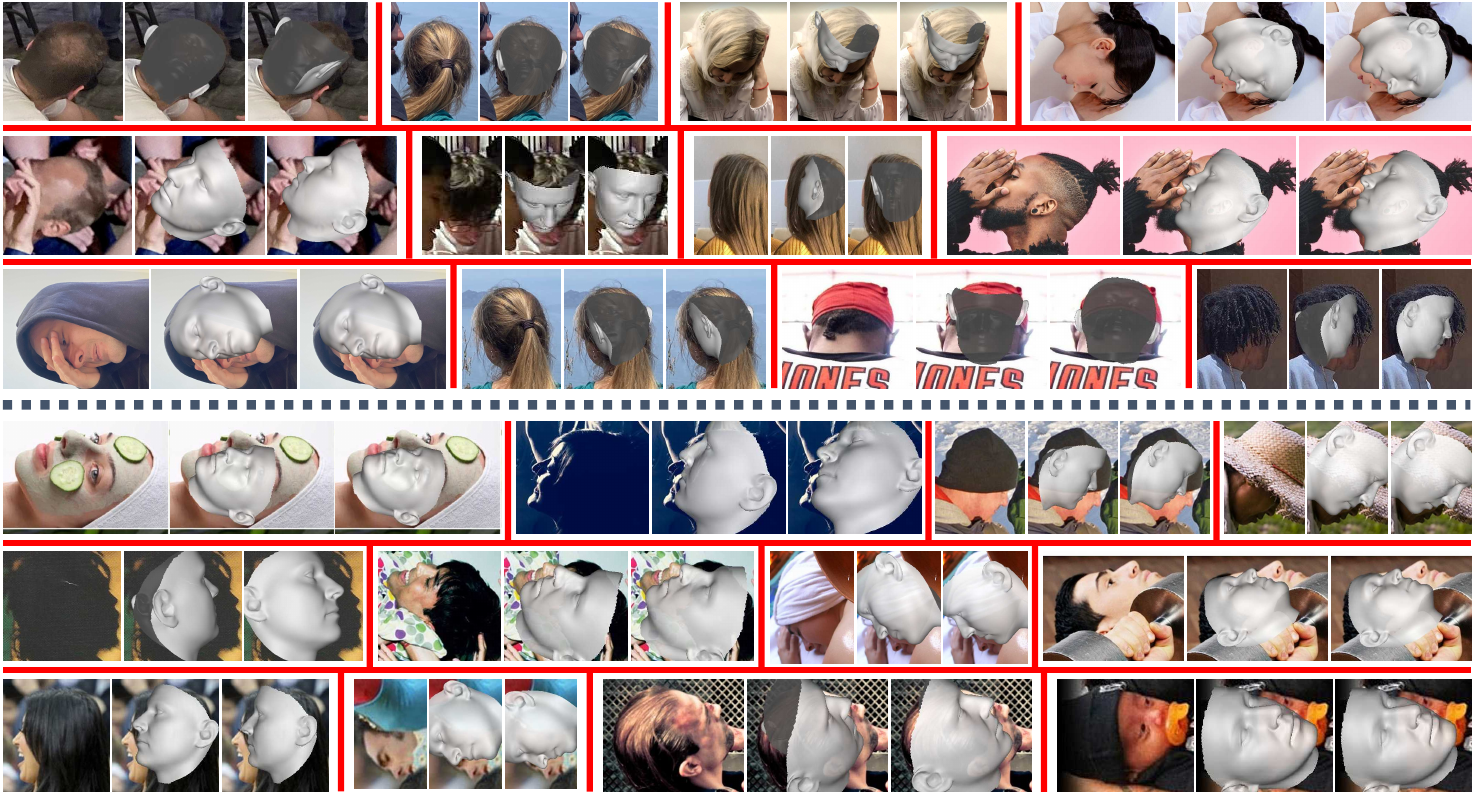}
	\caption{\textbf{Extended qualitative comparisons on extreme full-range samples from DAD-3DHeads (\texttt{test} split in the top part and \texttt{val} split in the bottom part).} In each sampled case, from left to right, are the original image, the visualization with ground-truth (GT) labels, and the result of the MaGA prediction. Please note that the rendered human faces included are used solely to provide a more intuitive illustration of 3D orientation following SemiUHPE~\cite{zhou2025semi}. Even on severely occluded viewpoints and extreme rear-view poses where facial features are completely invisible and only the back of the head appears, single-pass MaGA ($K=4 \to 1$) reliably recovers the true 3D head orientation.}
	\label{fig:app_qual_dad}
	\vspace{-10pt}
\end{figure}

\textbf{Fair Baseline Reproduction and Per-Category Breakdown Across All 12 Classes.}
A critical consideration when benchmarking on Pascal3D+ is ensuring strict parity in network architecture, optimization schedule, and dataset splitting. Specifically, the original publications for the three specialized manifold and probabilistic rotation methods—Matrix Fisher \cite{mohlin2020probabilistic}, Implicit-PDF \cite{murphy2021implicit}, and Rotation Laplace \cite{yin2023a}—did not report complete per-category results under our unified Protocol~A setting, as their original setups differed in backbone selection, mini-batch size, training epochs, and exact train/test split configurations. To guarantee a strictly fair and apples-to-apples comparison, we re-trained all three methods from their official open-source implementations under our identical Protocol~A pipeline using the same ResNet-50 backbone, mini-batch size ($B=32$), training epochs, and data split. Under this standardized regime, our reproduced implementations of Matrix Fisher, Implicit-PDF, and Rotation Laplace match or outperform contemporaneous contrastive-learning and render-and-compare baselines such as PoseContrast \cite{xiao2021posecontrast} and NeMo \cite{wang2021nemo}, whose results are taken directly from their original papers. This parity confirms the fidelity and competitiveness of our reproductions. Nevertheless, across both overall metrics and individual categories, all three specialized manifold formulations remain clearly outperformed by our full MaGA framework, providing solid quantitative grounding for our state-of-the-art claims.

Table~\ref{tab:app_pascal_per_class} details the per-category median geodesic error ($\mathrm{MedErr}$ in degrees) and angular accuracy ($\mathrm{Acc@30^\circ}$) across all $12$ Pascal3D+ categories under Protocol~A using a single shared ResNet-50 regressor without CAD shape priors. Across geometrically distinct categories with clear front--back and top--bottom structural asymmetry (such as \texttt{aero}, \texttt{bus}, \texttt{car}, \texttt{mbike}, and \texttt{train}), single-pass MaGA substantially reduces median angular error and eliminates $180^\circ$ antipodal flips compared with both deterministic 6D+SVD baselines and re-trained probabilistic manifold models. Even on visually challenging categories exhibiting strong bilateral or near-axial symmetry (such as \texttt{boat}, \texttt{bottle}, \texttt{chair}, and \texttt{table}), multi-view chordal $L_2$ averaging combined with $\mathbb{Z}_2$-mirror equivariance yields consistent gains over single-branch regression.

\begin{figure}[t]
	\centering
	\includegraphics[width=\textwidth]{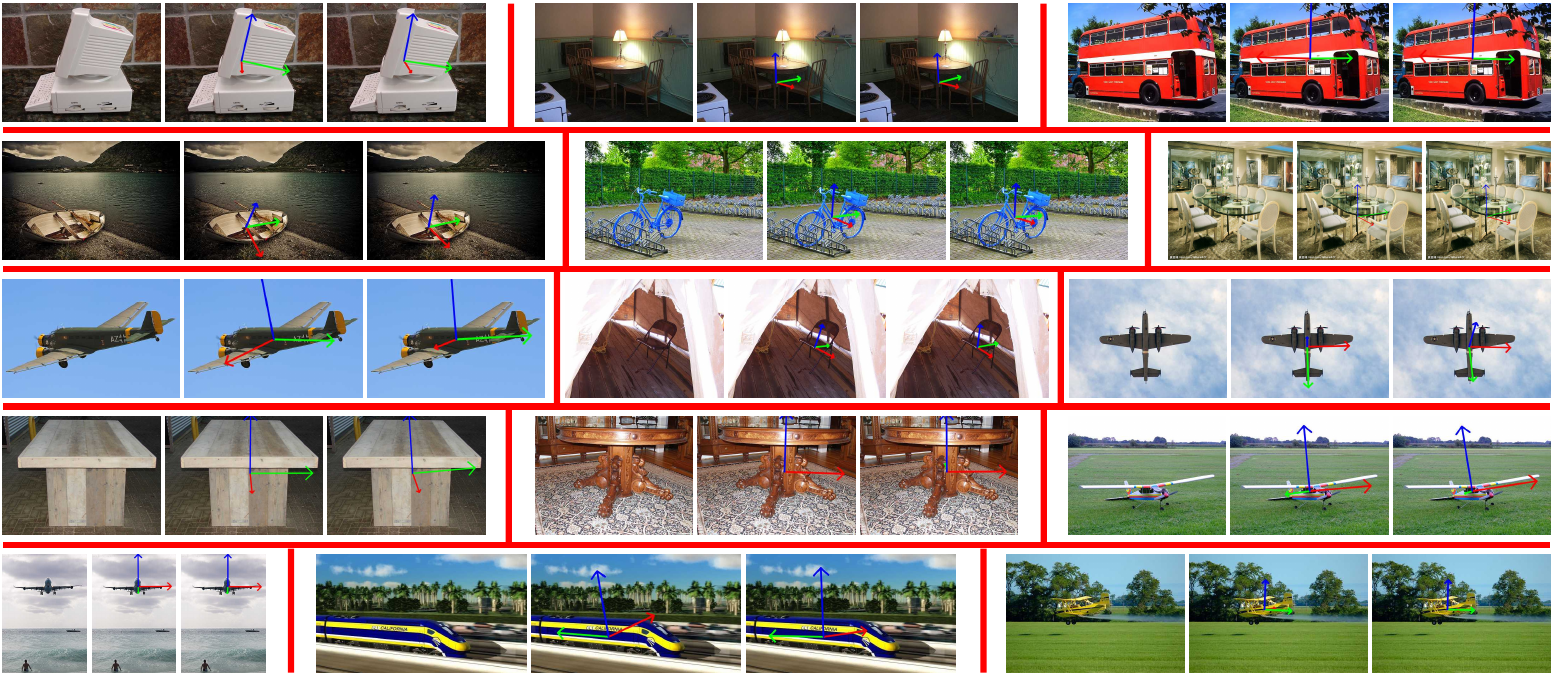}
	\caption{\textbf{Extended qualitative comparisons on Pascal3D+ (ResNet-50 backbone, single-pass $K=1$ inference).} In each test case, from left to right, are the original image, the visualization with ground-truth (GT) labels, and the result of the MaGA prediction. MaGA suppresses $180^\circ$ front--back flips and background-clutter sensitivity across diverse rigid object geometries without CAD model priors.}
	\label{fig:app_qual_pascal}
	\vspace{-10pt}
\end{figure}

\subsection{Cross-Benchmark Qualitative Visualizations (AFLW2000, DAD-3DHeads, and Pascal3D+)}
\label{app:ext_qual}

To complement Figure~\ref{fig:qualitative} in the main paper, Figures~\ref{fig:app_qual_aflw}, \ref{fig:app_qual_dad}, and~\ref{fig:app_qual_pascal} present extended qualitative comparisons across challenging test and validation samples from \textbf{DAD-3DHeads}, cross-domain real-world faces from \textbf{AFLW2000} (trained solely on synthetic 300W-LP), and category-agnostic 3D objects from \textbf{Pascal3D+}.

\begin{itemize}
    \item \textbf{Cross-Domain In-the-Wild Faces (AFLW2000, Figure~\ref{fig:app_qual_aflw}):} Under severe illumination shifts, extreme yaw angles ($|\text{yaw}| > 75^\circ$), and partial facial occlusion by hands, hair, or sunglasses, single-branch 6D regressors trained on synthetic 300W-LP frequently exhibit large yaw/roll drift due to domain-induced feature noise. Distilling multi-augmentation and $\mathbb{Z}_2$-mirror consensus during training enables single-pass MaGA to preserve accurate 3D facial alignment without test-time ensembles.
    \item \textbf{Unconstrained Full-$\mathcal{SO}(3)$ and Rear-View Head Poses (DAD-3DHeads \texttt{test} and \texttt{val} Splits, Figure~\ref{fig:app_qual_dad}):} We curate additional extreme samples from both the \texttt{test} split ($2{,}746$ images) and held-out \texttt{val} split ($4{,}312$ images) of DAD-3DHeads covering the full spherical $\mathcal{SO}(3)$ range. Notably, these cases include severe out-of-plane rotations, upside-down or strongly tilted viewpoints, and extreme rear-view poses ($|\mathrm{yaw}| > 150^\circ$) where the face is completely invisible and only the back of the head appears in the frame. Whereas single-branch baselines frequently suffer $180^\circ$ front--back inversions or large pitch/roll drift once facial landmarks vanish, single-pass MaGA ($K=4 \to 1$) accurately recovers the 3D head orientation by leveraging holistic cranial and shoulder geometry distilled via multi-view chordal averaging and $\mathbb{Z}_2$-mirror conjugation.
    \item \textbf{Category-Agnostic Rigid Objects (Pascal3D+, Figure~\ref{fig:app_qual_pascal}):} Across diverse object categories with cluttered backgrounds, perspective foreshortening, and front--back structural similarity (e.g., \texttt{car}, \texttt{aero}, \texttt{chair}, and \texttt{boat}), single-branch baselines are prone to $180^\circ$ heading reversals or unstable in-plane roll estimates. MaGA produces geometrically consistent 3D bounding-box orientations across categories using a single shared ResNet-50 backbone.
\end{itemize}

\begin{figure}[t]
	\centering
	\includegraphics[width=\textwidth]{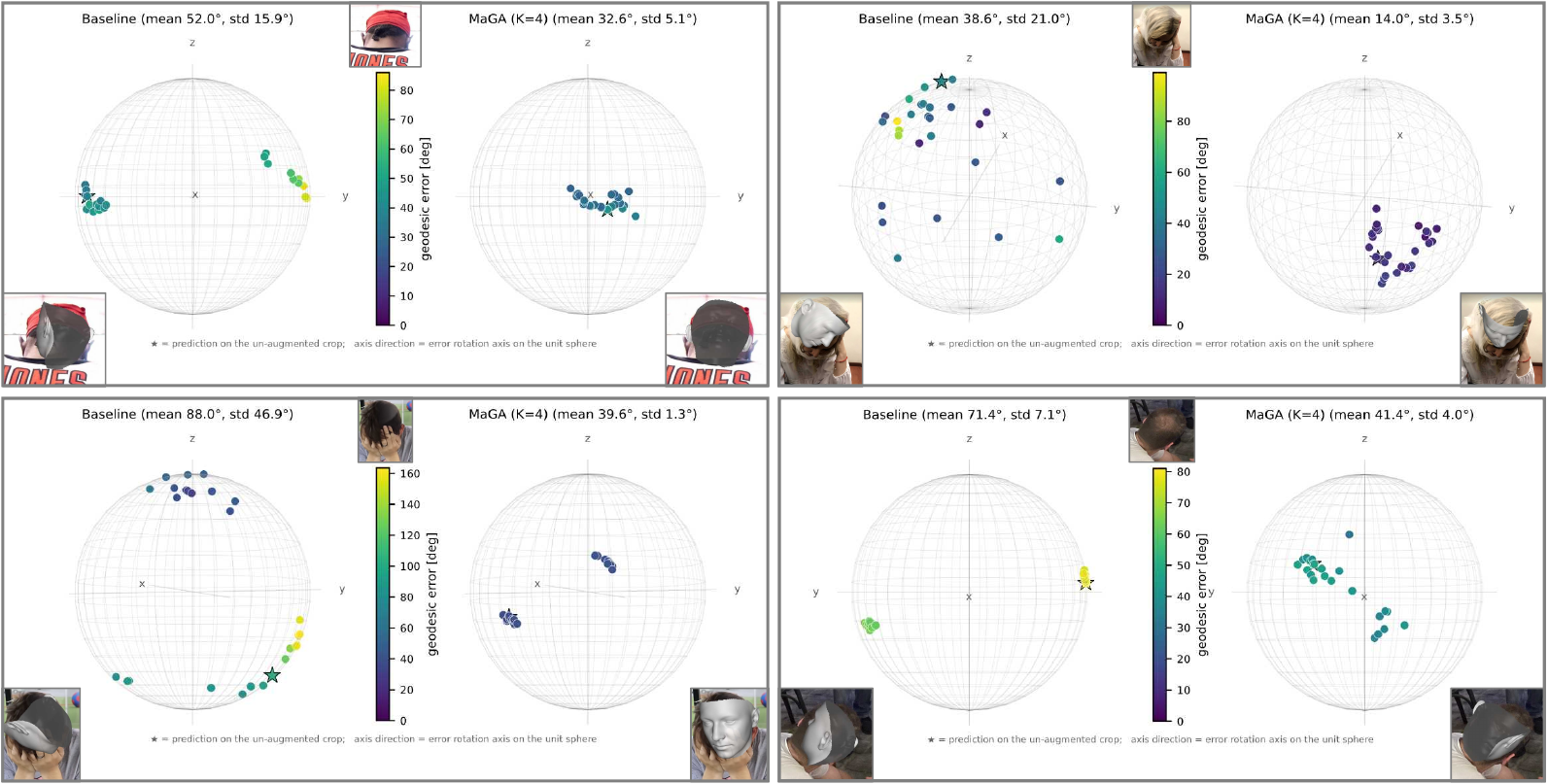}
	\caption{\textbf{Additional spherical tangent-space dispersion analysis under $N=30$ stochastic perturbations.} Each point denotes the unit error rotation axis $\mathbf{u}_m \in \mathbb{S}^2$ colored by geodesic error $\vartheta_m$, and $\star$ denotes the unaugmented prediction. MaGA substantially contracts both mean error and angular dispersion compared with the single-branch baseline.}
	\label{fig:app_dispersion}
	\vspace{-10pt}
\end{figure}

\subsection{Additional Spherical Tangent-Space Dispersion Visualizations}
\label{app:ext_disp}

To further illustrate the variance-contraction behavior established in Proposition~\ref{propA}, Figure~\ref{fig:app_dispersion} presents additional spherical error-axis dispersion plots across $N = 30$ stochastic appearance and framing perturbations on challenging occluded and large-pose test samples. For each perturbed input $I^{(m)}$ ($m = 1, \dots, 30$), we compute the relative error rotation $E^{(m)} = \hat{R}^{(m)} R_{\mathrm{gt}}^\top = \exp(\vartheta_m [\mathbf{u}_m]_\times)$ and project its unit rotation axis $\mathbf{u}_m \in \mathbb{S}^2$ onto the unit sphere colored by geodesic angle $\vartheta_m$. Whereas the single-branch, MaGA ($K=4 \to 1$) concentrates perturbed predictions into a tight unimodal cluster around the unaugmented prediction (with reduced mean error and standard deviation).

\subsection{Failure Case Analysis and Physical Ambiguity Boundaries}
\label{app:ext_failure}

\begin{figure}[t]
	\centering
	\includegraphics[width=\textwidth]{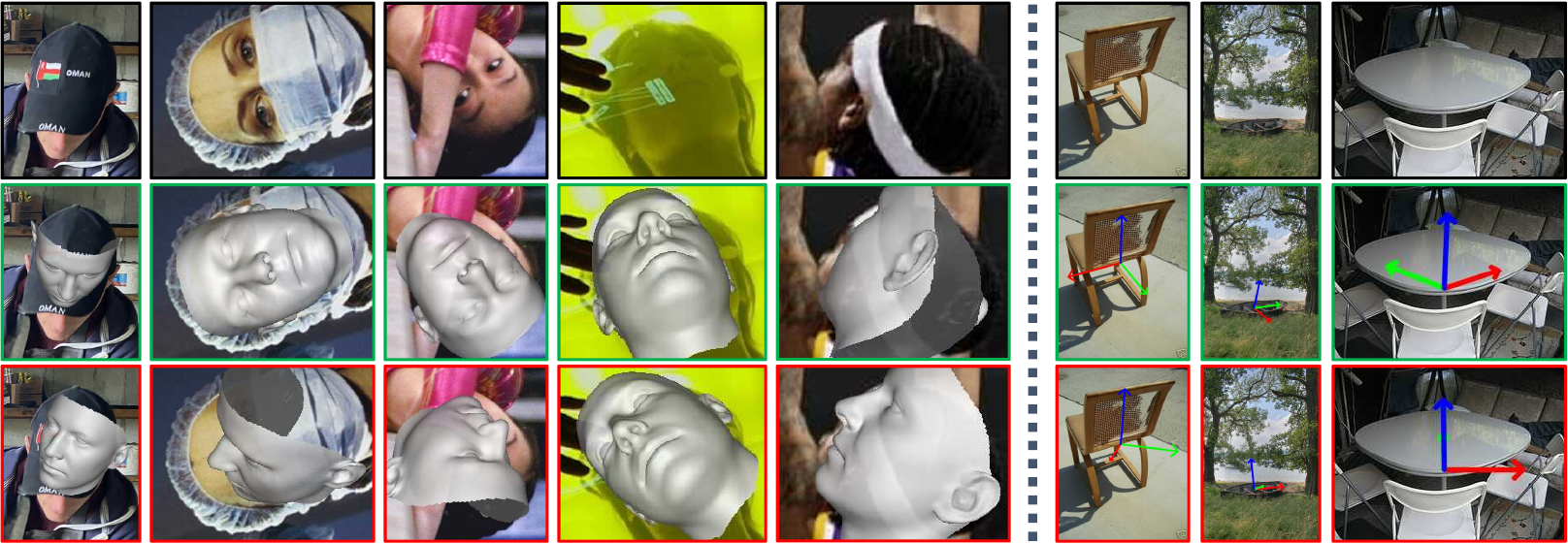}
	\caption{\textbf{Representative failure cases from DAD-3DHeads (left part) and Pascal3D+ (right part).} In each test case, from top to down, are the original image, the visualization with ground-truth (GT) labels, and the unperfect result of the MaGA prediction.  Residual errors primarily arise when single-view RGB observations lack physical cues to resolve continuous rotational symmetry, completely featureless rear views, or severe crop truncation.}
	\label{fig:app_failures}
	\vspace{-10pt}
\end{figure}

While MaGA substantially reduces tangent-space estimation variance across all tested benchmarks, analyzing its residual errors reveals three fundamental physical boundaries inherent to deterministic single-image $\mathcal{SO}(3)$ regression (illustrated in Figure~\ref{fig:app_failures}):

\begin{enumerate}
    \item \textbf{Continuous Axial Symmetry Ambiguity:} In Pascal3D+, instances of nearly rotationally symmetric categories—such as textureless \texttt{bottle} objects or circular \texttt{table} tops—exhibit almost identical 2D projections under rotations around their vertical symmetry axis. Because a single RGB view lacks visual landmarks to disambiguate azimuth around the symmetry axis, deterministic unimodal regressors must commit to a single point estimate on $\mathcal{SO}(3)$, resulting in large geodesic residuals along the symmetric orbit.
    \item \textbf{Featureless Extreme Rear-View Poses and Backbone Inductive Bias:} On DAD-3DHeads, extreme rear-view head poses ($|\text{yaw}| > 150^\circ$) where the entire face is occluded by uniform hair or headwear provide minimal local geometric cues. Notably, empirical inspection across backbones reveals a strong interaction between extreme-angle ambiguity and backbone inductive bias: on extreme rear-view cases (e.g., $\text{yaw} \approx +171^\circ$), local convolutional backbones (such as RepVGG) can suffer near-$180^\circ$ front--back inversions ($>160^\circ$ error), whereas global self-attention backbones (DINOv3-B) leverage holistic head-and-shoulder contour context to keep errors near $6^\circ\text{--}10^\circ$.
    \item \textbf{Severe Crop Truncation and Multi-Object Clutter:} When target objects in Pascal3D+ are heavily truncated by image boundaries or severely occluded by foreground clutter (e.g., $<25\%$ visible object area), discriminative geometric edges are absent, causing both baseline and MaGA predictions to regress toward category-level canonical priors. Extending MaGA to probabilistic belief representations or coupled $\mathbf{SE}(3)$ multi-view fusion represents a promising avenue for resolving such irreducible single-view ambiguities.
\end{enumerate}

\end{document}